\PassOptionsToPackage{table}{xcolor}
\documentclass[11pt]{article}

\usepackage[final]{acl}

\usepackage{times}
\usepackage{latexsym}

\usepackage[T1]{fontenc}

\usepackage[utf8]{inputenc}

\usepackage{microtype}

\usepackage{inconsolata}

\usepackage{graphicx}
\usepackage{subcaption}

\usepackage{hyperref}
\usepackage{url}
\usepackage{booktabs}
\usepackage{multirow}
\usepackage{amsmath,amssymb,amsfonts,amsthm}
\usepackage{mathtools}
\usepackage{enumitem}
\usepackage{algorithm}
\usepackage{algorithmic}
\usepackage{cleveref}
\usepackage{natbib}
\usepackage[table]{xcolor}
\usepackage{xspace}

\usepackage{pifont}
\usepackage{makecell}

\usepackage{comment}

\usepackage[most]{tcolorbox}

\newcommand{\cmark}{\ding{51}}
\newcommand{\xmark}{\ding{55}}

\newtheorem{theorem}{Theorem}
\newtheorem{proposition}{Proposition}
\newtheorem{lemma}{Lemma}
\newtheorem{corollary}{Corollary}
\newtheorem{assumption}{Assumption}

\newtheorem{remark}{Remark}

\newcommand{\R}{\mathbb{R}}

\newcommand{\diag}{\operatorname{diag}}
\ifXeTeX
\newcommand{\RASP}{\textup{\textsc{Rasp}}\xspace}
\else
\newcommand{\RASP}{\textls[40]{\textup{\textsc{Rasp}}}\xspace}
\fi
\newcommand{\teal}{\textsc{Teal}\xspace}
\newcommand{\wanda}{\textsc{Wanda}\xspace}
\newcommand{\griffin}{\textsc{Griffin}\xspace}
\newcommand{\rgemv}{\textsc{RGEMV}}
\definecolor{raspblue}{HTML}{EAF1FB}
\newtcolorbox{takeawaybox}{
    colback=raspblue,
    colframe=gray!70,
    boxrule=0.6pt,
    arc=2pt,
    left=6pt,
    right=6pt,
    top=5pt,
    bottom=5pt
}

\title{Residual-Aware Sparsification and Pruning: \\
Protecting Principal Subspaces During Sparsification or Pruning}

\author{
  Jonathan Pilault$^{1}$,
  Atah Nuh Mih$^{1}$,
  Filip Grigorov$^{1}$,
  Zhan Su$^{1,2}$\thanks{
    Corresponding author: \texttt{zhan.su@hh.se}.
  } \\
  $^{1}$Prizmal AI,
  $^{2}$Halmstad University\\
  \texttt{jonathan.pilault@prizmal.ai}
}

\begin{document}
\maketitle
\begin{abstract}
Linear layers account for much of the parameter count and memory traffic in large language models (LLMs). Pruning and activation-sparsity methods reduce these costs, but channel-level masks can disrupt dominant singular directions of the original projection.
We propose \textbf{Residual-Aware Sparsification and Pruning} (\RASP{}), a training-free wrapper that protects a low-rank principal component and confines sparsification to the residual.
For each targeted weight matrix \(W=L_r+R_r\), \RASP{} replaces direct masking \(WM\) with \(L_r+R_rM\).
The resulting linear approximation error is bounded by the residual singular-value tail, providing an explicit rank-controlled trade-off.
At 50\% equivalent sparsity, \RASP{} improves average generation scores by up to 7.33 points over \griffin{}, 7.93 over \wanda{}, and 2.10 over \teal{} across the evaluated Llama and Gemma models.
On Gemma 2 9B IT, \teal{}+\RASP{} also exceeds dense inference on four individual generation benchmarks.
A custom sparse kernel combines sparse weight loading with a low-rank correction and reduces latency by approximately 40\%--46\% relative to the dense baseline in an H100 projection benchmark.
Code is available at \url{https://github.com/PrizmalAi/RASP}.
\end{abstract}

\section{Introduction}

\begin{figure}[!t]
    \centering
    \includegraphics[width=\columnwidth,keepaspectratio]{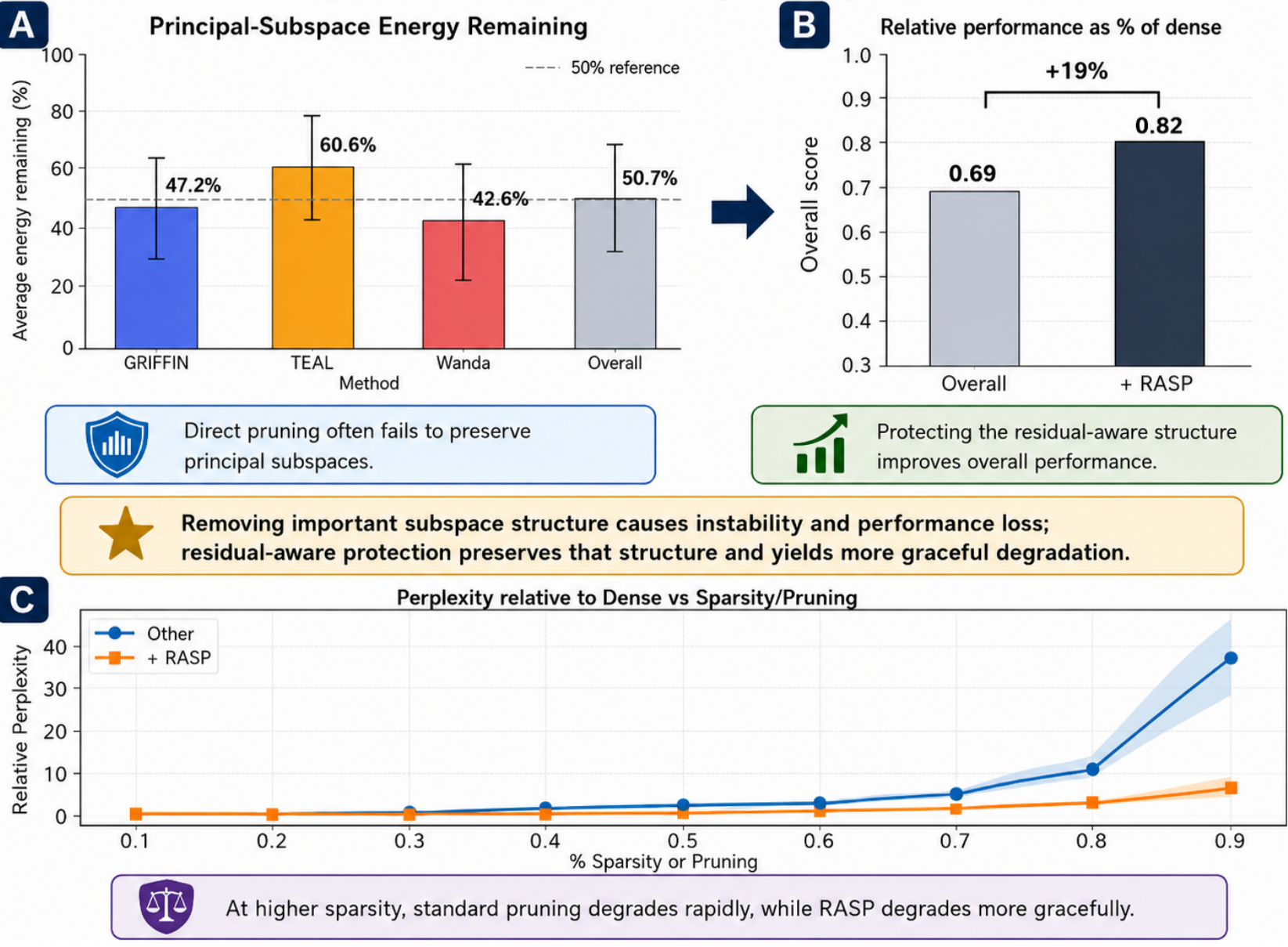}
    \caption{
    Direct pruning and activation-sparsity masks remove energy from the principal subspace, measured as
    \(\|L_r(I-M)\|_F^2 / \|L_r\|_F^2\).
    Preserving residual-aware structure with \RASP{} improves relative performance.
    As sparsity increases, direct pruning yields exponentially increasing relative
    perplexity, whereas \RASP{} degrades more linearly.
    }
    \label{fig:motivation}
\end{figure}

Structured pruning and activation sparsity promise cheaper large language model
(LLM) inference by removing or skipping feed-forward network (FFN) channels.
However, channel-level sparsification is a coordinate-wise operation, while the transformations learned by MLP projections are organized in global directions.
A channel can receive a low magnitude, weight--activation, or prompt-level top-\(k\) score while still participating in a dominant singular direction of
the projection. 
Removing such channels can damage the principal subspace of the layer, introducing approximation error that compounds across transformer blocks and decoding steps. Figure~\ref{fig:motivation} illustrates this failure mode:
direct masks remove substantial principal-subspace energy, and the resulting performance degradation becomes increasingly severe at high sparsity.

Prior work has addressed LLM inference cost through post-training weight pruning and activation sparsity. 
SparseGPT showed that massive GPT-family models can be pruned in one shot using layer-wise second-order reconstruction, achieving high unstructured sparsity without retraining \citep{frantar2023sparsegpt}. 
\wanda{} later showed that a simple weight--activation score can prune pretrained LLMs without retraining or weight updates, avoiding the expensive reconstruction step \citep{sun2023wanda}. 
More recent inference-time
sparsification methods reduce FFN computation through structured channel
selection or activation masking: \griffin{} uses prompt-conditioned activation
statistics to select sequence-level FFN experts during generation
\citep{dong2024prompt}, while \teal{} applies training-free magnitude-based
activation sparsity throughout the model \citep{liu2024teal}.

We propose \textbf{Residual-Aware Sparsification and Pruning} (\RASP{}), a training-free
wrapper for pruning and activation-sparsity methods. Rather than
introducing a new saliency score or threshold, \RASP{} changes the object being pruned. 
For each targeted projection \(W\), \RASP{} computes an SVD decomposition $W = L_r + R_r$,
where \(L_r\) contains the top-\(r\) singular directions and \(R_r\) is the
residual. 
Given any diagonal keep-mask \(M\) selected by an existing pruning or
activation-sparsity rule, \RASP{} replaces the usual direct approximation
\(WM\) with $\widetilde W_{r,M} = L_r + R_rM.$
Thus, the principal component is always evaluated densely, while sparsification
is confined to the residual branch. This makes \RASP{} complementary to
\griffin{}, \wanda{}, \teal{}, and other channel-selection rules: the same mask
can be used, and its destructive effect is restricted to the lower-energy
residual correction.
The resulting linear form also recovers R-Sparse for matching masks and low-rank factors \citep{zhang2025rsparse}; Section~\ref{sec:related_work} and Appendix~\ref{sec:related_comparison} discuss this relationship.

This simple change yields a direct approximation guarantee. For the linear
surrogate,
$W-\widetilde W_{r,M}=R_r(I-M)$,
and therefore
\[
    \|W-\widetilde W_{r,M}\|_2
    \le
    \|R_r\|_2
    =
    \sigma_{r+1}(W).
\]
The rank \(r\) is an explicit error-control knob: increasing \(r\) shrinks the component exposed to pruning. 
Empirically, this structural protection consistently improves training-free sparsification.
Across Llama and Gemma models at various sparsities and ranks, \RASP{} \emph{generally improves} generation, reasoning, and classification over other methods.
At 50\% equivalent sparsity, \teal{}+\RASP{} also exceeds dense inference on four individual generation benchmarks for Gemma 2 9B IT.
We also implement a sparse residual-only GEMV (\rgemv{}) kernel, combining a dense low-rank path with sparse residual computation during autoregressive decoding.
In summary, this paper makes the following contributions:

\begin{figure*}[!tb]
    \centering
    \includegraphics[width=1\textwidth]{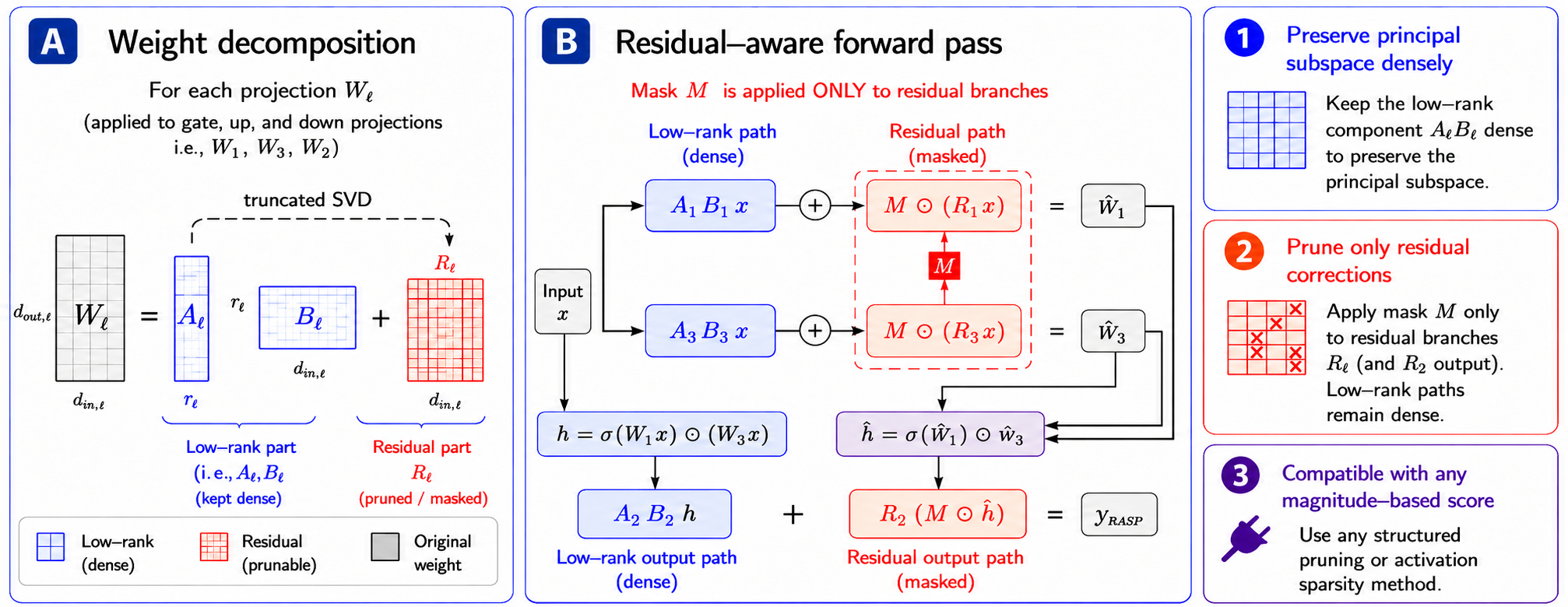}
    \caption{
    Overview of the \RASP{} structure.
    Each projection matrix is decomposed into a dense low-rank principal
    component and a residual component. Existing pruning or activation-sparsity
    masks are then applied only to the residual component, preserving the
    principal subspace densely.
    }
    \label{fig:overview}
\end{figure*}

\begin{itemize}[leftmargin=*, itemsep=0.15em, topsep=0.2em, parsep=0pt, partopsep=0pt]
    \item We identify a structural failure mode of direct sparsification:
    channel-saliency masks can remove energy from dominant singular subspaces.
    \item We propose \RASP{}, a training-free wrapper that preserves a dense
    low-rank principal component, sparsifies only the residual, and supports sparse decoding with our \rgemv{} kernel.
    \item We prove that the linear \RASP{} error is bounded by the residual singular tail, \(\sigma_{r+1}(W)\), yielding a rank-controlled sparsity trade-off.
    \item We show that \RASP{} improves \griffin{}, \wanda{}, and \teal{} across generation, classification, and reasoning benchmarks.
\end{itemize}

\section{Background and Preliminaries}
\label{sec:background}

We use a column-vector convention. For an input activation
\(x\in\mathbb{R}^{d_{\mathrm{in}}}\) and projection
\(W\in\mathbb{R}^{d_{\mathrm{out}}\times d_{\mathrm{in}}}\), the dense linear
output is
$
    y = Wx .
$
During autoregressive decoding, applying such projections across all transformer
MLP blocks incurs substantial memory traffic. Structured pruning and activation
sparsity reduce this cost by constructing a binary channel keep-mask
\(M=\diag(m)\), with \(m_j\in\{0,1\}\), so that masked channels can be skipped.

For a column mask, direct sparsification uses
\[
    W_{\mathrm{direct}} = WM,
    \qquad
    W-W_{\mathrm{direct}} = W(I-M).
\]
This formulation is efficient, but it treats coordinate directions as the unit of pruning. 
Let
\[
    W = L_r + R_r
\]
be a rank-\(r\) truncated-SVD decomposition, where \(L_r\) is the principal low-rank component and \(R_r\) is the residual. 
Then direct masking gives
\[
    W(I-M) = L_r(I-M) + R_r(I-M).
\]
Thus, a direct mask can remove energy from the principal component \(L_r\), not only from the residual correction. 
\RASP{} is designed to avoid this failure by preserving \(L_r\) and applying masks only to \(R_r\).

\section{Methodology}
\label{sec:methodology}

We now describe \textbf{Residual-Aware Sparsification and Pruning} (\RASP{}).
As illustrated in Figure~\ref{fig:overview}, \RASP{} is a wrapper around an existing pruning or activation-sparsity rule. 
\RASP{} changes where that mask is applied. 
Instead of masking the full projection, \RASP{} preserves a dense principal component and applies the mask only to the residual branch.

\subsection{Problem Statement}
\label{subsec:problem_statement}

\textbf{Problem.}
Consider a linear projection
\(W\in\mathbb{R}^{d_{\mathrm{out}}\times d_{\mathrm{in}}}\) and an input
activation \(x\in\mathbb{R}^{d_{\mathrm{in}}}\). A channel-selection method
produces a diagonal keep-mask \(M=\diag(m)\), where \(m_j\in\{0,1\}\). Direct
sparsification applies this mask to the original projection,
\(y_{\mathrm{direct}}=WMx\), which gives approximation error
$$
    Wx-y_{\mathrm{direct}} = W(I-M)x .
$$
As discussed in Section~\ref{sec:background}, this error can include components
from the principal subspace of \(W\). Our goal is to use the same mask \(M\)
while preventing it from directly removing the dominant singular directions.

\subsection{Residual-Aware Masking}
\label{subsec:residual_aware_masking}

For each targeted projection, \RASP{} computes a rank-\(r\) truncated-SVD
decomposition
$$
    \begin{aligned}
        W&=L_r+R_r,\\
        L_r&=U_r\Sigma_rV_r^\top,\quad R_r=W-L_r.
    \end{aligned}
$$
The low-rank component \(L_r\) contains the top-\(r\) singular directions and is
kept dense. The residual component \(R_r\) is exposed to sparsification. Given
the same keep-mask \(M\) that would be used by the underlying pruning rule,
\RASP{} computes
$$
    y_{\RASP}
    =
    (L_r+R_rM)x .
$$
Equivalently, the residual-aware surrogate weight is
\(\widetilde W_{r,M}=L_r+R_rM\). Thus, \(M=I\) recovers the dense projection,
while \(M=0\) reduces the layer to the protected rank-\(r\) backbone \(L_r\).
For intermediate sparsity levels, the principal component remains dense and only
the residual correction is pruned.

When useful for inference, the dense principal component can be parameterized as
$$
    L_r=A_rB_r,
    \quad
    A_r=U_r\Sigma_r^{1/2},
    \quad
    B_r=\Sigma_r^{1/2}V_r^\top .
$$

\subsection{Properties of the \RASP{} Operator}
\label{subsec:rasp_properties}

We now state the key properties of the residual-aware operator. These results
explain why applying an existing mask to \(R_r\), rather than directly to \(W\),
changes the error structure and gives a budget-aware justification for
residual-aware pruning.

\begin{lemma}[Residual-only approximation error]
\label{lem:method_residual_only_error}
Let \(W=L_r+R_r\), where \(L_r\) is the rank-\(r\) SVD approximation of \(W\) and \(R_r=W-L_r\). 
For any binary diagonal keep-mask \(M\), define
$$
    \widetilde W_{r,M}=L_r+R_rM .
$$
Then the pruning error is confined to the residual branch:
$$
    W-\widetilde W_{r,M}=R_r(I-M).
$$
Consequently,
$$
    \|W-\widetilde W_{r,M}\|_2
    \le
    \sigma_{r+1}(W).
$$
\end{lemma}

\begin{proof}
See Appendix~\ref{subsec:residual_only_bound}.
\end{proof}

\begin{takeawaybox}
\noindent
Increasing \(r\) directly shrinks the part of the projection that can be damaged
by pruning.
\end{takeawaybox}

\begin{lemma}[Rank--sparsity interpolation]
\label{lem:method_rank_sparsity_interpolation}
Let \(M_\rho\) denote a mask with residual sparsity \(\rho\), where \(M_0=I\) and \(M_1=0\), and define
$$
    \widetilde W_{r,\rho}=L_r+R_rM_\rho .
$$
Then \(\RASP{}\) interpolates between direct pruning, dense inference, and
low-rank approximation:
$$
\begin{aligned}
    r=0 &\Rightarrow \widetilde W_{0,\rho}=WM_\rho,\\
    \rho=0 &\Rightarrow \widetilde W_{r,0}=W,\\
    \rho=1 &\Rightarrow \widetilde W_{r,1}=L_r .
\end{aligned}
$$
\end{lemma}

\begin{proof}
See Appendix~\ref{subsec:rank_sparsity_interpolation}.
\end{proof}

\begin{takeawaybox}
\noindent
\RASP{} acts as a continuum between the underlying pruning method and a protected low-rank approximation.
\end{takeawaybox}

\begin{theorem}[When \RASP{} beats equal-budget direct pruning]
\label{thm:method_rasp_equal_budget}
Let \(W\in\mathbb{R}^{m\times n}\), and let \(W=L_r+R_r\), where
\(L_r=A_rB_r\) is the rank-\(r\) SVD approximation of \(W\).
Let \(P(R_r,q)\) be a residual column-pruning operator that keeps \(q\) columns
of \(R_r\), and define the \RASP{} approximation
$
    \widetilde W_{r,q}
    =
    A_rB_r + P(R_r,q).
$
Ignoring support-index metadata, \(\widetilde W_{r,q}\) has parameter count
\(r(m+n)+mq\). Let \(P(W,k)\) be a direct column-pruning operator on \(W\) with
the same parameter budget, so that
$$
    mk = r(m+n)+mq,
    \quad
    k=q+\frac{r(m+n)}{m}.
$$
Assume \(q,k\in\{0,\ldots,n\}\) are integers. Let \(c_{(1)}\ge\cdots\ge c_{(n)}\) denote the sorted column norms of \(W\). If
$$
    \|R_r-P(R_r,q)\|_F^2
    <
    \sum_{j>k}c_{(j)}^2,
$$
then
$$
    \|W-\widetilde W_{r,q}\|_F^2
    <
    \|W-P(W,k)\|_F^2
$$
for every direct top-\(k\) column-pruning rule \(P(W,k)\).
\end{theorem}

\begin{proof}
See Appendix~\ref{subsec:beat_direct_pruning}.
\end{proof}

\begin{takeawaybox}
\noindent
When the residual pruning error is smaller than the unavoidable dropped energy of direct pruning, residual-aware pruning is strictly better at the same parameter count.
\end{takeawaybox}

\noindent The same parameter accounting defines \emph{equivalent sparsity}. For a projection with \(q\) retained residual columns and rank \(r\),
\[
    \rho_{\mathrm{eq}}
    = 1-\frac{r(m+n)+mq}{mn}.
\]
Thus, matching equivalent sparsity accounts for the low-rank overhead as well as the retained residual columns.

\subsection{\RASP{} for Gated MLPs}
\label{subsec:rasp_mlp}

Modern LLMs typically use gated MLPs such as SwiGLU. Let
\(x\in\mathbb{R}^{d_{\mathrm{model}}}\), and let
$$
    W_1,W_3\in\mathbb{R}^{d_{\mathrm{ff}}\times d_{\mathrm{model}}},
    \qquad
    W_2\in\mathbb{R}^{d_{\mathrm{model}}\times d_{\mathrm{ff}}}
$$
denote the gate-, up-, and down-projection matrices, respectively. The dense block computes
$$
    h=\sigma(W_1x)\odot(W_3x),
    \qquad
    y=W_2h .
$$

\RASP{} decomposes each projection,
$$
    W_i=L_{i,r}+R_{i,r},
    \qquad
    i\in\{1,2,3\}.
$$
An existing sparsification rule then produces FFN-channel scores \(s\). For a
target sparsity \(\rho\), we keep \(k=(1-\rho)d_{\mathrm{ff}}\) channels and
construct \(M=\diag(m)\), where
$$
    m_j =
    \begin{cases}
    1, & \text{if } s_j \in \mathrm{TopK}(s,k),\\
    0, & \text{otherwise}.
    \end{cases}
$$

Since \(M\) acts on the FFN channel dimension, it left-multiplies the residual
branches of the up and gate projections and right-multiplies the residual branch
of the down projection:
$$
    \widehat h =
    \sigma\big((L_{1,r}+MR_{1,r})x\big)
    \odot
    \big((L_{3,r}+MR_{3,r})x\big),
$$
$$
    y_{\RASP}
    =
    L_{2,r}h
    +
    R_{2,r}M\widehat h .
$$
The low-rank paths remain dense, while the selected mask affects only the
residual corrections. This is the forward-pass structure shown in
Figure~\ref{fig:overview}.

\subsection{\RASP{} Theoretical GFLOPs Reduction}
\label{subsec:gflops}

We estimate the theoretical decoding-time GFLOPs reduction obtained by wrapping \griffin{} and \teal{} with \RASP{}.
We count the dense matrix-vector cost as $2mn$ FLOPs.  
For residual sparsity $\rho$ and rank-$r$, the  \RASP{}-wrapped projection cost is therefore
approximated as
\begin{equation}
\label{eq:gflops}
\begin{aligned}
    \mathrm{FLOPs}_{\mathrm{RASP}}(W)
    &=
    2(1-\rho)mn \\
    &\quad + 2r(m+n).
\end{aligned}
\end{equation}

\subsection{Hardware-efficient Customized Kernels}
\label{subsec:kernel}

We implement a Triton-based~\citep{triton} sparse Residual-GEMV (\rgemv) kernel for the equivalent \RASP{} forward form $y_{\mathrm{RASP}} = W M x + A_r B_r (I-M)x .$
The first term, \(WMx\), reuses the \teal{}-style sparse activation path: the kernel thresholds the input activation, identifies the retained coordinates, selectively loads the corresponding column-major weight columns, and accumulates the sparse matrix-vector product during autoregressive decoding.
The second term is implemented as a lightweight low-rank correction: the dropped coordinates \((I-M)x\) are first compressed by \(B_r\) into a rank-\(r\) vector, which is then expanded by \(A_r\) and fused into the sparse GEMV epilogue.  
This implementation avoids materializing the dense residual matrix \(R_r=W-A_rB_r\), preserves the optimized sparse weight-loading behavior of the \teal{} kernel, and adds only a small low-rank correction for channels removed by the activation mask.

\section{Related Work}
\label{sec:related_work}

\paragraph{Pruning and activation sparsity.}
SparseGPT and \wanda{} reduce post-training compression error through second-order reconstruction and weight--activation saliency, respectively \citep{frantar2023sparsegpt,sun2023wanda}.
LLM-Pruner, FLAP, and SliceGPT target structured compression \citep{ma2023llmpruner,An_Zhao_Yu_Tang_Wang_2024,ashkboos2024slicegpt}.
For sparse inference, DejaVu predicts contextual sparsity, PowerInfer exploits activation locality, and \griffin{} selects prompt-conditioned FFN channels \citep{pmlr-v202-liu23am,song2024powerinfer,dong2024prompt}.
\teal{} and CATS use activation thresholding, while LaRoSA sparsifies rotated activations \citep{liu2024teal,lee2024cats,larosa2025}.
WINA and WiSparse incorporate weight information into channel selection; WiSparse also allocates sparsity across blocks and layers \citep{wina2025,chen2026wisparse}.
SparseInfer studies sentence-conditioned neuron selection \citep{wang2026sparseinfer}, while \citet{szatkowski2026universal} characterize activation-sparsity tolerance across modern LLMs.
These selection rules motivate separating mask construction from the weight component exposed to sparsification.

\paragraph{Rank-aware sparse inference.}
R-Sparse combines a full-weight projection of retained input channels with a low-rank projection of dropped channels \citep{zhang2025rsparse}.
For the same mask \(M\) and low-rank component \(L_r\), its linear form \(WMx+L_r(I-M)x\) equals \((L_r+R_rM)x\).
\RASP{} adopts a residual-aware wrapper formulation for channel-mask rules and analyzes the approximation error of a protected principal component.
Appendix~\ref{sec:related_comparison} states the exact linear equivalence and distinguishes it from whole-MLP equivalence.

\paragraph{Sparse-plus-low-rank compression.}
LoSparse combines low-rank and sparse weight components \citep{pmlr-v202-li23ap}.
OATS, HASSLE-free, SSLC, and 3BASiL optimize composite approximations through alternating decomposition, output reconstruction, or ADMM-based updates \citep{zhang2025oats,makni2025hassle,zong2025sslc,makni2025threebasil}.
CAP couples RPCA decomposition with global rank and sparsity allocation, whereas SALAAD induces sparse and low-rank structure during training \citep{zhou2026cap,ma2026salaad}.
\RASP{} fixes the principal component of the original projection and applies a selected channel mask to its residual, providing a different construction from jointly fitting both components.
PRISM also uses principal-subspace and residual-derived signals to guide importance scoring and sparsity allocation \citep{wen2026prism}.

\paragraph{Low-rank approximation and compensation.}
ASVD, SVD-LLM, and Swift-SVD study low-rank weight approximation; PiSSA uses principal components to initialize fine-tuning adapters \citep{yuan2025asvdactivationawaresingularvalue,wang-etal-2025-svd-llm,qi2026swiftsvd,meng2024pissa}.
EoRA adds low-rank compensation to compressed models, while SPON learns input-independent activations to stabilize sparse representations \citep{liu2026eora,xu2026spon}.
A geometric perspective on coordinate pruning and low-rank folding is developed by \citet{saukh2026cutless}.
These works distinguish fitting compression errors, learning compensatory activations, and preserving a chosen principal projection, as detailed in Appendix~\ref{sec:related_comparison}.

\section{Experimental Results}
\label{sec:experiments}

We evaluate \RASP{} on generation, classification, and reasoning benchmarks, then analyze its computational cost and sensitivity to rank and prefill sparsification.



\subsection{Experimental setup}
\label{subsec:setup}

\paragraph{Backbone Models.}
We evaluate \RASP{} on several decoder-only language models, including
Llama-family models (3B, 8B, and 70B) \citep{grattafiori2024llama}, Gemma 2 models (2B and 9B) \citep{team2024gemma}, and DeepSeek-R1-distilled Qwen models \citep{guo2025deepseek}. 
For the Llama and Gemma models, we use instruction-tuned variants for our experiments.

\paragraph{Tasks.}
We evaluate on generation, reasoning, classification, code, and reading
comprehension benchmarks. Representative tasks include GSM8K \citep{cobbe2021training}, MATH500 \citep{lightman2024let}, CoQA \citep{reddy2019coqa},
HumanEval \citep{chen2021evaluating}, Qasper \citep{dasigi2021dataset}, ARC \citep{clark2018think}, HellaSwag \citep{zellers2019hellaswag}, WinoGrande \citep{sakaguchi2021winogrande}, and MMLU \citep{hendrycks2020measuring}. 

\paragraph{Baselines.}

\begin{table}[tbh]
\centering
\small
\resizebox{\columnwidth}{!}{%
\begin{tabular}{lcccc}
\toprule
\textbf{Method} 
& \makecell{\textbf{Weight/channel}\\\textbf{pruning}} 
& \makecell{\textbf{Activation}\\\textbf{sparsity}} 
& \makecell{\textbf{Structured}\\\textbf{mask}} 
& \makecell{\textbf{Calibration}\\\textbf{data}} \\
\midrule
\wanda{}   & \cmark & \xmark & \xmark & \cmark \\
\griffin{} & \cmark & \xmark & \cmark & \xmark \\
\teal{}    & \xmark & \cmark & \cmark & \cmark \\
\bottomrule
\end{tabular}%
}
\caption{
Taxonomy of representative post-training sparsification methods used as base
methods in our experiments.
}
\label{tab:baseline_taxonomy}
\end{table}

We compare dense inference against the underlying pruning or sparsification
methods and their \RASP-wrapped variants that are summarized in Table~\ref{tab:baseline_taxonomy}. 
\griffin{}  \citep{dong2024prompt} treats standard MLP layers as a pseudo-Mixture of Experts (MoE). 
It uses prompt-phase activation statistics to select channels that remain active during subsequent generation.
When combined with
\griffin{}, \RASP{} preserves the dominant FFN subspace while using prompt-level
statistics to select residual experts. 
When combined with \wanda{} \citep{sun2023wanda}, it restricts
weight-activation pruning to the residual correction. 
When combined with \teal{} \citep{liu2024teal}, it turns magnitude-based activation sparsity into residual-only activation sparsity.

\paragraph{Implementation.}
We use LM Evaluation Harness for all experiments~\cite{eval-harness}. We report task accuracy or task-specific score, average benchmark score,
\emph{equivalent sparsity} (defined in Section~\ref{subsec:rasp_properties}), perplexity where applicable, and wall-clock decoding
latency. Implementation and evaluation details are provided in Appendix~\ref{sec:expanded_implentation_setup}. 


\subsection{Main results}
\label{subsec:main_results}

\paragraph{Generation Tasks}

\begin{table}[tbh]
\centering
\resizebox{\columnwidth}{!}{
\begin{tabular}{l|ccc|cc}
\hline
                                 & \multicolumn{3}{c|}{Llama 3 (Instruct)}                                                                                   & \multicolumn{2}{c}{Gemma 2 (IT)}                                                                         \\ \cline{2-6} 
\multirow{-2}{*}{Method / Model} & 3.2 3B                                 & 3 8B                                   & 3 70B                     & 2B                                     & 9B                                                         \\ \hline
Dense                            & 43.95                                  & 44.90                                  & 53.84                        & 34.69                                  & 44.86                                                      \\ \hline
\griffin{}                          & 23.70                                  & 22.89                                  & 38.85                         & 15.94                                  & 31.60                                                      \\
+ \RASP{}                  & \cellcolor{raspblue}\textbf{31.03} & \cellcolor{raspblue}\textbf{27.15} & \cellcolor{raspblue}\textbf{44.79} & \cellcolor{raspblue}\textbf{20.02} & \cellcolor{raspblue}\textbf{38.69}                              \\ \hline
\wanda{}                            & 23.95                                  & 23.92                                  & 38.81                        & 15.55                                  & \multicolumn{1}{r}{32.80}                                  \\
+ \RASP{}                   & \cellcolor{raspblue}\textbf{31.88} & \cellcolor{raspblue}\textbf{29.65} & \cellcolor{raspblue}\textbf{45.23} & \cellcolor{raspblue}\textbf{20.04} & \multicolumn{1}{r}{\cellcolor{raspblue}\textbf{38.76}} \\ \hline
\teal{}                             & 42.01                                  & 39.90                                  & 52.06                         & 31.79                                  & \multicolumn{1}{r}{44.41}                                  \\
+ \RASP{}                   & \cellcolor{raspblue}\textbf{42.54} & \cellcolor{raspblue}\textbf{42.00} & \cellcolor{raspblue}\textbf{52.44} & \cellcolor{raspblue}\textbf{32.50} & \multicolumn{1}{r}{\cellcolor{raspblue}\textbf{44.47}} \\ \hline
\end{tabular}
}
\caption{{
Results on six generation-style benchmarks: GSM8K, MATH500, CoQA, HumanEval,
Qasper, and XSum. Reported values are averages over the six tasks; full
per-task results are in Appendix~\ref{sec:expanded_results}. Dense rows are not
sparse. All other rows use equivalent sparsity \(=0.5\), and all \RASP{} variants use rank
\(r=256\).
}}
\label{tab:gen_results_summary}
\end{table}

Table~\ref{tab:gen_results_summary} reports average scores over six generation benchmarks at 50\% equivalent sparsity.
\RASP{} improves the average score for every base method and model in the table.
On Llama 3.2 3B Instruct, it raises the \griffin{} score from 23.70 to 31.03 and the \wanda{} score from 23.95 to 31.88, gains of 7.33 and 7.93 points, respectively.
The largest gain over \teal{} is 2.10 points on Llama 3 8B Instruct.
On Gemma 2 9B IT, \teal{}+\RASP{} exceeds dense inference on MATH500, CoQA, Qasper, and XSum, although its six-task average remains below dense inference (44.47 versus 44.86).
These results show that protecting the principal component improves average generation performance across the evaluated sparsification rules.



\paragraph{Classification Tasks} We next evaluate the effectiveness of \RASP{} on downstream classification objectives, reporting both the average accuracy across six 0-shot tasks and performance on the 5-shot MMLU benchmark. 
The results across the Llama model family are summarized in Table~\ref{tab:classification_single_column}. 
\RASP{} generally improves classification performance, with the most consistent gains on MMLU. 
In Table~\ref{tab:classification_single_column}, \RASP{}  improves 5-shot MMLU for every base method and model size, while the six-task 0-shot average improves in most settings. 
This suggests \RASP{} is especially useful for recovering performance on knowledge-heavy classification benchmarks under 50\% sparsity.

\begin{table}[tbh]
\centering
\small
\setlength{\tabcolsep}{2.5pt}
\begin{tabular}{llcc}
\hline
Model & Method & Avg Acc (0-shot) & MMLU (5-shot) \\
\hline
\multirow{7}{*}{\shortstack[l]{Llama 3.2\\3B Instruct}}
& Dense & 65.95 & 60.76 \\
& \griffin{} & 62.64 & 45.07 \\
& \cellcolor{raspblue}+ \RASP{} & \cellcolor{raspblue}\textbf{63.61} & \cellcolor{raspblue}\textbf{52.30} \\
& \wanda{} & 62.88 & 46.21 \\
& \cellcolor{raspblue}+ \RASP{} & \cellcolor{raspblue}\textbf{64.04} & \cellcolor{raspblue}\textbf{53.17} \\
& \teal{} & 63.74 & 55.31 \\
& \cellcolor{raspblue}+ \RASP{} & \cellcolor{raspblue}\textbf{64.18} & \cellcolor{raspblue}\textbf{56.94} \\
\hline
\multirow{7}{*}{\shortstack[l]{Llama 3\\8B Instruct}}
& Dense & 71.24 & 66.77 \\
& \griffin{} & 66.89 & 51.20 \\
& \cellcolor{raspblue}+ \RASP{} & \cellcolor{raspblue}\textbf{67.89} & \cellcolor{raspblue}\textbf{57.58} \\
& \wanda{} & 67.20 & 52.15 \\
& \cellcolor{raspblue}+ \RASP{} & \cellcolor{raspblue}\textbf{67.90} & \cellcolor{raspblue}\textbf{58.65} \\
& \teal{} & \textbf{69.22} & 61.41 \\
& \cellcolor{raspblue}+ \RASP{} & \cellcolor{raspblue}68.92 & \cellcolor{raspblue}\textbf{62.85} \\
\hline
\multirow{7}{*}{\shortstack[l]{Llama 3\\70B Instruct}}
& Dense & 77.48 & 80.22 \\
& \griffin{} & 75.34 & 72.38 \\
& \cellcolor{raspblue}+ \RASP{} & \cellcolor{raspblue}\textbf{76.35} & \cellcolor{raspblue}\textbf{76.65} \\
& \wanda{} & 75.63 & 72.60 \\
& \cellcolor{raspblue}+ \RASP{} & \cellcolor{raspblue}\textbf{76.04} & \cellcolor{raspblue}\textbf{77.05} \\
& \teal{} & 75.97 & 77.99 \\
& \cellcolor{raspblue}+ \RASP{} & \cellcolor{raspblue}\textbf{76.50} & \cellcolor{raspblue}\textbf{78.69} \\
\hline
\end{tabular}
\caption{{
Classification results at sparsity \(=0.5\). Avg. is the mean accuracy over
six zero-shot tasks: HellaSwag (HS), PIQA, BoolQ, ARC-Easy (ARC-e),
ARC-Challenge (ARC-c), and WinoGrande (WinoG). MMLU is evaluated 5-shot and
reported separately. Dense rows are not sparse, and all \RASP{} variants use
rank \(r=256\). Higher is better for all metrics.
}}
\label{tab:classification_single_column}
\end{table}

The largest MMLU gain is 7.23 percentage points for \griffin{}+\RASP{} on Llama 3.2 3B Instruct.
\RASP{} also improves MMLU when paired with the stronger \teal{} baseline; on Llama 3 8B Instruct, accuracy increases from 61.41\% to 62.85\%.
The six-task zero-shot average improves in eight of nine settings, with a 0.30-point decrease for \teal{}+\RASP{} on Llama 3 8B Instruct.
Thus, the classification gains are most consistent on MMLU, while aggregate zero-shot gains depend on the base method and model.

\paragraph{Reasoning Tasks}
We further evaluate \RASP{} on DeepSeek-R1-distilled Qwen 1.5B and 7B models, using \teal{} as the base sparsification method. As shown in
Table~\ref{tab:reasoning_results}, \RASP{} improves the average reasoning score
over \teal{} on both model sizes. On DeepSeek-R1-Distill-Qwen 1.5B, \RASP{}
raises the average score from 35.09 to 40.21, with gains on all three benchmarks. 
On the 7B model, \RASP{} also improves all three benchmarks. 
\RASP{} increases the average score from 57.20 to 60.33 with a gain on AIME24 from 36.67 to 43.33. 
This suggests that residual-aware sparsification improves reasoning performance on average.

\begin{table}[tbh]
\centering
\small
\setlength{\tabcolsep}{3pt}
\begin{tabular}{llrrrr}
\hline
Model & Method & GSM8K & MATH & AIME & Avg. \\
\hline
\multirow{3}{*}{\shortstack[l]{DS-R1 Distill \\Qwen 1.5B}}
& Dense & 54.59 & 55.40 & 26.67 & 45.55 \\
& \teal{} & 47.08 & 48.20 & 10.00 & 35.09 \\
& \cellcolor{raspblue}+ \RASP{}
& \cellcolor{raspblue}\textbf{50.95}
& \cellcolor{raspblue}\textbf{53.00}
& \cellcolor{raspblue}\textbf{16.67}
& \cellcolor{raspblue}\textbf{40.21} \\
\hline
\multirow{3}{*}{\shortstack[l]{DS-R1 Distill \\Qwen 7B}}
& Dense & 76.04 & 64.60 & 56.67 & 65.77 \\
& \teal{} & 74.53 & 60.40 & 36.67 & 57.20 \\
& \cellcolor{raspblue}+ \RASP{}
& \cellcolor{raspblue}\textbf{76.27}
& \cellcolor{raspblue}\textbf{61.40}
& \cellcolor{raspblue}\textbf{43.33}
& \cellcolor{raspblue}\textbf{60.33} \\
\hline
\end{tabular}
\caption{{
Reasoning results on DeepSeek-R1-Distill-Qwen 1.5B and 7B. Dense rows are not
sparse; \teal{} and \teal{}+\RASP{} rows use sparsity \(=0.5\). MATH denotes
MATH500, and AIME denotes AIME24. All \RASP{} variants use rank \(r=256\).
}}
\label{tab:reasoning_results}
\end{table}

\paragraph{Inference Efficiency.}

\begin{figure}[tbh]
    \centering
    \includegraphics[width=\linewidth]{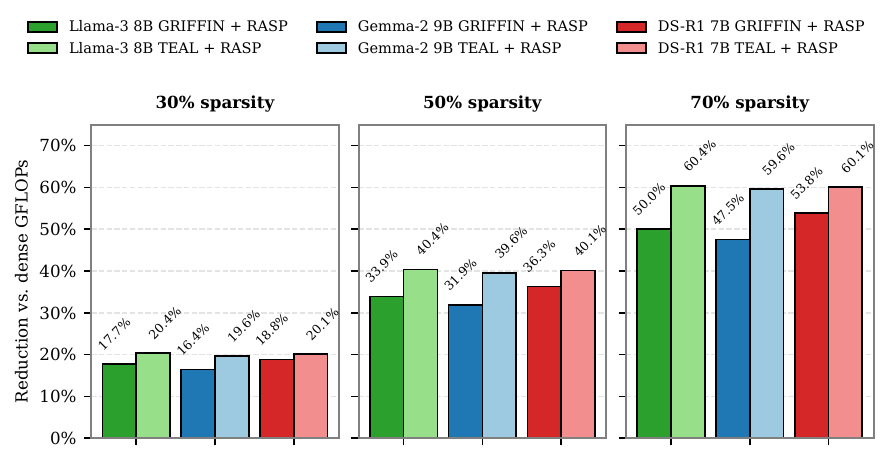}
    \caption{
    GFLOPs reduction for \RASP{}-wrapped methods at 30\%, 50\%, and 70\% sparsity. Each panel reports the reduction relative to dense transformer-block linear GFLOPs.
    }
    \label{fig:rasp_gflops_reduction}
\end{figure}

As described in Section~\ref{subsec:gflops}, we calculate the GFLOPs reduction compared to a dense model.
For \griffin{}+\RASP{}, we apply this accounting only to the MLP projections, since \griffin{} selects FFN experts during generation.  
For \teal{}+\RASP{}, we apply it to all transformer-block linear projections, since \teal{} targets activation sparsity across the model's linear layers.
As shown in Figure~\ref{fig:rasp_gflops_reduction}, \RASP{} reduces the transformer-block linear GFLOPs by up to 60.4\% on Llama-3 8B, 59.6\% on Gemma-2 9B and 60.1\% on DeepSeek-R1 7B.

\begin{figure}[tbh]
    \centering
    \includegraphics[width=1.0\linewidth]{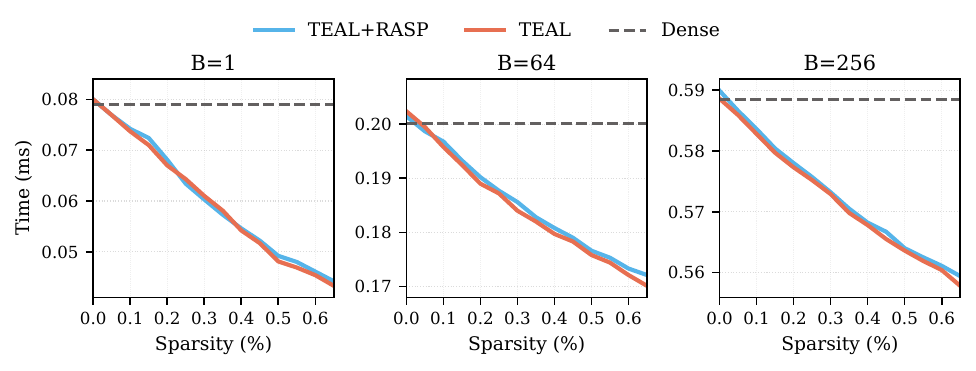}
    \caption{
    H100 latency for TEAL+RASP and TEAL across equivalent sparsity levels and batch sizes \(B \in \{1,64,256\}\) on a Llama 3 8B MLP projection.
    }
    \label{fig:h100_speed}
\end{figure}

As described in Section~\ref{subsec:kernel}, we implement a \rgemv{} Triton kernel and report its decoding latency in Figure~\ref{fig:h100_speed}.
We benchmark a Llama-3 8B MLP projection with \(X \in \mathbb{R}^{B \times T \times 4096}\), \(W \in \mathbb{R}^{4096 \times 14336}\), and sequence length \(T=128\).
\teal{}+\RASP{} closely tracks \teal{} across sparsity levels while preserving the residual-aware low-rank path.
At batch size \(B=1\), \rgemv{} reduces latency by approximately 46\% at 65\% equivalent sparsity and 40\% at 50\% equivalent sparsity relative to the dense projection baseline. These measurements characterize the projection kernel rather than end-to-end model latency. 

\begin{figure*}[!t]
    \centering
    \includegraphics[width=1\textwidth]{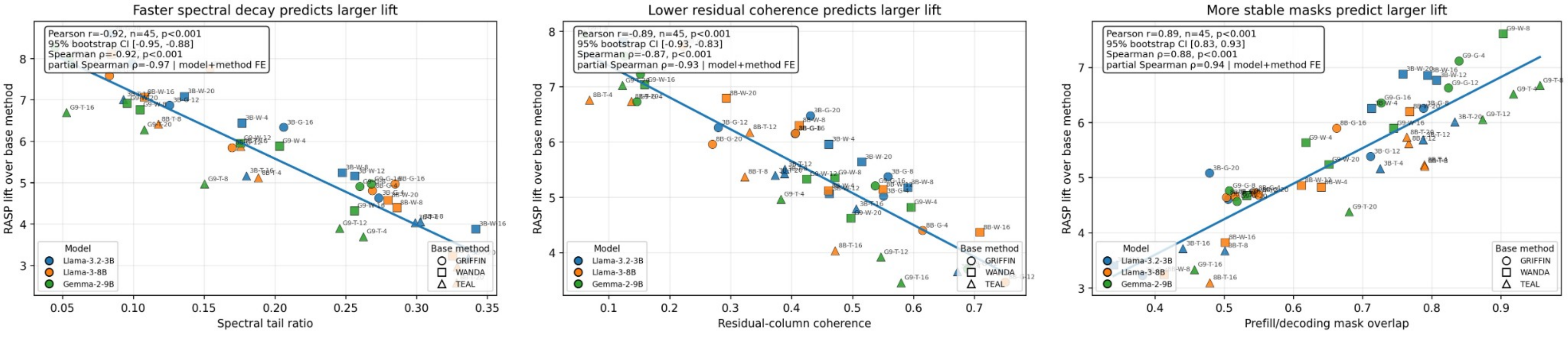}
    \caption{
    Structural diagnostics of RASP lift. 
    Each point is a model--method--layer measurement at fixed sparsity and task aggregation.  
    RASP lift is larger when spectral tail mass is smaller, residual-column coherence is lower, and prefill/decoding masks are more stable. 
    All three trends have the predicted sign and remain significant under Spearman correlation and model/base-method fixed-effect controls.
    }
    \label{fig:rasp_structural_diagnostics}
\end{figure*}

\section{Ablations and Analysis}
\label{subsec:ablations}

We analyze how rank, spectral structure, and prefill sparsification affect \RASP{} performance.

\subsection{How does rank affect performance?}
Appendix~\ref{subsec:rank} evaluates rank using WikiText perplexity at fixed equivalent sparsity. Intermediate ranks give the best perplexity, reflecting the trade-off between protecting the principal component and retaining residual computation. This experiment measures model-level performance, whereas the singular-value-tail bound controls the local linear approximation error.

\paragraph{What structural conditions favor RASP?}

We next test whether the empirical gains from RASP follow the structural conditions suggested by the theory (see experimental setup in Section~\ref{app:structural_diagnostics}).
Figure~\ref{fig:rasp_structural_diagnostics} reports model--method--layer measurements at fixed sparsity and task aggregation. 
\RASP{} lift is largest when the singular spectrum has a smaller tail, when residual columns are less coherent, and when masks selected during prefill remain stable during decoding. 
The observed correlations are strong and have the predicted signs: spectral tail ratio is negatively correlated with RASP lift ($r=-0.92$), residual-column coherence is also negatively correlated with lift ($r=-0.89$), and prefill/decoding mask overlap is positively correlated with lift ($r=0.89$), with all relationships significant at $p<0.001$. 
These trends persist under rank-based correlation and after controlling for model and base-method fixed effects across the evaluated settings. 
\begin{takeawaybox}
\noindent
\RASP{} is most beneficial when the protected low-rank component captures the dominant projection structure and the residual branch is both diffuse and mask-stable.
\end{takeawaybox}

\subsection{How does prefill sparsification affect performance?}
\begin{figure}[tbh]
    \centering
    \includegraphics[width=0.95\linewidth]{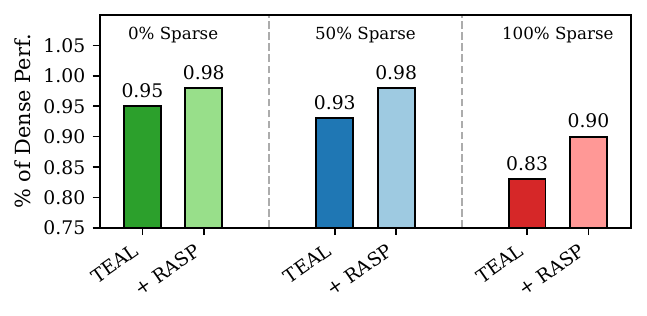}
    \vspace{-1em}
    \caption{{ Relative performance on generation tasks at various \% prefill sparsification for \teal{} and \teal{} + \RASP{}.}}
    \label{fig:prefill sparsification}
\end{figure}

We study the effect of prefill sparsification on generation tasks for \teal{} and \RASP{} + \teal{} with Llama 3.2 3B Instruct and present the results in Figure \ref{fig:prefill sparsification}. Our comparison includes the performance relative to the dense model when we do not sparsify the prefill (0\% prefill sequence) and when we apply sparsity = $0.5$ to half of the prefill sequence (50\%) and the full prefill sequence (100\%). 
Figure~\ref{fig:prefill sparsification} shows that \RASP{} reduces the degradation associated with sparsifying prefill tokens. Appendix~\ref{tab:prefill_pruning} provides the per-task scores and aggregate differences from dense inference.

\begin{takeawaybox}
\noindent
\RASP{} reduces the performance loss from prefill sparsification in the evaluated settings, while preserving the dense low-rank path.
\end{takeawaybox}




\subsection{Additional generation results}
\label{subsec:additional_generation_results}

\paragraph{Performance at higher sparsity.}
Table~\ref{tab:gen_sparsity_scaling} summarizes the six-task
averages for Llama 3.2 3B Instruct across sparsity levels
ranging from 50\% to 90\%. \RASP{} consistently improves
performance across all three sparsification methods and
sparsity levels. At 70\% sparsity, \RASP{} improves
\griffin{}, \wanda{}, and \teal{} by 10.50, 10.50, and
6.00 points, respectively. At 90\% sparsity, wrapping
\teal{} with \RASP{} yields an improvement of 11.00 points,
from 13.50 to 24.50, corresponding to an 81.5\% relative
improvement. As sparsity increases, conventional sparsification
methods discard an increasingly large fraction of the original
model parameters, making the preservation of salient information
particularly important. By restricting sparsification to the
residual component, \RASP{} mitigates the resulting performance
degradation while preserving the principal subspace.
The improvements across all three baselines highlight the
potential of \RASP{} to achieve a more favorable trade-off
between sparsity and model capabilities, particularly under
aggressive computational constraints.
Appendix~\ref{subsec:gen_sparsity_breakdown}
provides the task-level breakdown.

\begin{table}[tbh]
\centering
\small
\setlength{\tabcolsep}{2.5pt}
\resizebox{\columnwidth}{!}{%
\begin{tabular}{@{}lrrrrr@{}}
\toprule
Method & 50\% & 60\% & 70\% & 80\% & 90\% \\
\midrule
\griffin{} & 23.70 & 19.00 & 14.00 & 10.50 & 8.00 \\
\griffin{} + \RASP{} & \cellcolor{raspblue}\textbf{31.03} & \cellcolor{raspblue}\textbf{28.50} & \cellcolor{raspblue}\textbf{24.50} & \cellcolor{raspblue}\textbf{19.00} & \cellcolor{raspblue}\textbf{13.50} \\
\midrule
\wanda{} & 23.95 & 19.50 & 14.80 & 11.00 & 8.50 \\
\wanda{} + \RASP{} & \cellcolor{raspblue}\textbf{31.88} & \cellcolor{raspblue}\textbf{29.30} & \cellcolor{raspblue}\textbf{25.30} & \cellcolor{raspblue}\textbf{19.80} & \cellcolor{raspblue}\textbf{14.20} \\
\midrule
\teal{} & 42.01 & 38.00 & 31.50 & 22.50 & 13.50 \\
\teal{} + \RASP{} & \cellcolor{raspblue}\textbf{42.54} & \cellcolor{raspblue}\textbf{41.00} & \cellcolor{raspblue}\textbf{37.50} & \cellcolor{raspblue}\textbf{31.50} & \cellcolor{raspblue}\textbf{24.50} \\
\bottomrule
\end{tabular}%
}
\caption{Six-task average scores for Llama 3.2 3B Instruct across
sparsity levels ranging from 50\% to 90\%. \RASP{} consistently
improves performance across all sparsity levels and methods,
with increasingly pronounced gains under more aggressive
sparsification.}
\label{tab:gen_sparsity_scaling}
\end{table}

\paragraph{Additional sparsification baselines.}
Table~\ref{tab:slicegpt_wina_results} extends our evaluation
to SliceGPT~\citep{ashkboos2024slicegpt} and
WINA~\citep{wina2025} under the same experimental protocol.
\RASP{} improves SliceGPT by 6.0 and 5.0 points on the
3B and 8B backbones, respectively, while improving WINA
by 0.3 and 1.0 points. While the magnitude of the improvement
varies across methods, the gains are consistent across both
model scales. Notably, the benefits of \RASP{} extend to
sparsification methods with fundamentally different pruning
mechanisms, from structured dimensionality reduction in
SliceGPT to activation-aware sparsification in WINA.
These findings suggest that preserving the principal
subspace provides a complementary mechanism for mitigating
performance degradation, rather than being tied to a
particular sparsification strategy. This further supports
the versatility of \RASP{} as a general-purpose framework
for enhancing existing sparsification methods.

\begin{table}[tbh]
\centering

\setlength{\tabcolsep}{3pt}
\begin{tabular}{@{}lrr@{}}
\toprule
Method & \makecell{Llama 3.2\\3B Instruct} & \makecell{Llama 3\\8B Instruct} \\
\midrule
SliceGPT & 24.5 & 28.0 \\
SliceGPT + \RASP{} & \cellcolor{raspblue}\textbf{30.5} & \cellcolor{raspblue}\textbf{33.0} \\
\midrule
WINA & 42.6 & 41.3 \\
WINA + \RASP{} & \cellcolor{raspblue}\textbf{42.9} & \cellcolor{raspblue}\textbf{42.3} \\
\bottomrule
\end{tabular}
\caption{Six-task average scores for SliceGPT and WINA with and
without \RASP{}, following the same experimental protocol as
the other sparsification methods. The consistent performance
gains demonstrate the applicability of \RASP{} across diverse
sparsification approaches.}
\label{tab:slicegpt_wina_results}
\end{table}

\section{Conclusion}
\label{sec:conclusion}

We proposed \RASP{}, a residual-aware structured pruning framework that preserves
the principal low-rank component of MLP weights and applies pruning only to the
residual branch.
The theory predicts that \RASP{} should be most effective when the singular spectrum decays rapidly, when residual columns have low coherence, and when prefill-selected masks remain stable during decoding.
Across pruning rules and model families, \RASP{} provides a simple drop-in mechanism for improving accuracy--sparsity trade-offs while remaining compatible with sparse inference kernels.

\section*{Limitations}
\label{sec:limitations}

Our theoretical guarantees are derived for the linear \RASP{} surrogate and
local residual-output perturbations. Full gated MLPs introduce nonlinear
interactions through SiLU and multiplicative gating, which are not fully
captured by this analysis. Practical speedups also depend on efficient kernels and consistent realized sparsity. Therefore, nominal sparsity alone does not guarantee wall-clock acceleration.

\section*{Potential Risks}

While \RASP{} aims to reduce the computational cost of language model inference, increased accessibility and lower
deployment costs may also facilitate malicious applications.
Sparsification may disproportionately degrade capabilities that are not captured by standard benchmarks, including fairness, factual reliability, and safety alignment.
Furthermore, although more efficient inference can reduce energy consumption per generated token, increased overall usage may offset these environmental benefits.
We therefore recommend evaluating safety and reliability after sparsification, particularly before deployment in high-stakes applications.

\clearpage

\bibliography{custom}

\clearpage
\appendix

\section*{Appendix Overview}
This appendix provides additional theoretical and experimental details that
supplement the main text. Appendix~\ref{sec:theory} gives the full theoretical
analysis of \RASP{}, including the residual-only approximation and expected-error
bounds, budget-matched comparisons with direct column pruning, operator-norm and
column-spread conditions, rank--sparsity interpolation, and counterexamples that
clarify the limits of the theory. Appendix~\ref{sec:expanded_results} reports
expanded experimental results, including full benchmark tables,
prefill-sparsification experiments, LaRoSA experiments, and additional rank and
sparsity analyses. Appendix~\ref{sec:related_comparison} compares the wrapper formulation with rank-aware inference, composite compression, and compensation methods.

\section{Theoretical Analysis}
\label{sec:theory}

We analyze RASP through the lens of low-rank approximation and structured
column pruning. The goal is to formalize when preserving a dense low-rank
component and pruning only residual structure is preferable to directly pruning
the full weight matrix. Throughout this section, let
\[
    W\in\mathbb{R}^{m\times n}
\]
denote a dense projection matrix. Let its singular value decomposition be
\[
    W = U\Sigma V^\top,
\]
with singular values
\[
    \sigma_1(W)\ge \sigma_2(W)\ge \cdots \ge 0.
\]
For a target rank $r$, define the truncated-SVD approximation
\[
    L_r = U_r\Sigma_r V_r^\top,
\]
and the residual
\[
    R_r = W-L_r.
\]
We let:
\[
    A_r = U_r\Sigma_r^{1/2},
    \qquad
    B_r = \Sigma_r^{1/2}V_r^\top,
\]
so that
\[
    A_rB_r
    =
    U_r\Sigma_rV_r^\top
    =
    L_r.
\]
Here
\[
    A_r\in\mathbb{R}^{m\times r},
    \qquad
    B_r\in\mathbb{R}^{r\times n}.
\]
Thus the low-rank representation has a nominal parameter count
\[
    \mathrm{params}(A_r)+\mathrm{params}(B_r)=r(m+n).
\]

Let $M=\mathrm{diag}(m_1,\dots,m_n)$ be a diagonal keep-mask with
$m_j\in\{0,1\}$. For a kept-column set $S\subseteq[n]$, we also write $M_S$
for the corresponding diagonal mask. A top-$k$ column pruning operator keeps
$k$ columns of $W$ and zeroes the rest:
\[
    P(W,k)=WM_S,
    \qquad |S|=k.
\]
The parameter count of this pruned representation, ignoring support-index
metadata, is
\[
    \mathrm{params}(P(W,k)) = mk.
\]

\subsection{Residual-only approximation bound}
\label{subsec:residual_only_bound}

\RASP{} decomposes the weight matrix into a dense low-rank component and a residual
component, then applies pruning only to the residual. The corresponding linear
surrogate is
\[
    \widetilde W_{r,M}=L_r+R_rM.
\]
This differs from direct pruning $WM$ because the low-rank component $L_r$ is
never masked.

\begin{theorem}[Residual-only approximation error]
\label{thm:residual_only_error}
Let $W=L_r+R_r$, where $L_r$ is the rank-$r$ truncated-SVD approximation of
$W$ and $R_r=W-L_r$. Let $M$ be any diagonal keep-mask. Define
\[
    \widetilde W_{r,M}=L_r+R_rM.
\]
Then
\[
    W-\widetilde W_{r,M}=R_r(I-M).
\]
Consequently,
\[
\begin{aligned}
    \|W-\widetilde W_{r,M}\|_2
    &=
    \|R_r(I-M)\|_2 \\
    \le
    \|R_r\|_2 
    &=
    \sigma_{r+1}(W).
\end{aligned}
\]
and
\[
\begin{aligned}
    \|W-\widetilde W_{r,M}\|_F
    &=
    \|R_r(I-M)\|_F
    \le
    \|R_r\|_F \\
    &=
    \left(\sum_{i>r}\sigma_i(W)^2\right)^{1/2}.
\end{aligned}
\]
Moreover, for any input $x\in\mathbb{R}^n$,
\[
    \|Wx-\widetilde W_{r,M}x\|_2
    \le
    \sigma_{r+1}(W)\|x\|_2.
\]
\end{theorem}

\begin{proof}
By direct expansion,
\[
\begin{aligned}
    W-\widetilde W_{r,M}
    &=
    (L_r+R_r)-(L_r+R_rM) \\
    &=
    R_r-R_rM
    =
    R_r(I-M).
\end{aligned}
\]
This proves the exact residual-only error identity.

Since $M$ is a diagonal projector, $I-M$ is also a diagonal projector and
\[
    \|I-M\|_2\le 1.
\]
Therefore,
\[
\begin{aligned}
    \|W-\widetilde W_{r,M}\|_2
    &=
    \|R_r(I-M)\|_2 \\
    \le
    \|R_r\|_2\|I-M\|_2
    &\le
    \|R_r\|_2.
\end{aligned}
\]
Similarly,
\[
\begin{aligned}
    \|W-\widetilde W_{r,M}\|_F
    &=
    \|R_r(I-M)\|_F \\
    \le
    \|R_r\|_F\|I-M\|_2
    &\le
    \|R_r\|_F.
\end{aligned}
\]
Because $L_r$ is the rank-$r$ truncated-SVD approximation, the
Eckart--Young--Mirsky theorem gives
\[
    \|R_r\|_2=\sigma_{r+1}(W),
    \qquad
    \|R_r\|_F^2=\sum_{i>r}\sigma_i(W)^2.
\]
Finally, for any $x$,
\[
\begin{aligned}
    \|Wx-\widetilde W_{r,M}x\|_2
    &=
    \|R_r(I-M)x\|_2 \\
    \le
    \|R_r(I-M)\|_2\|x\|_2
    &\le
    \sigma_{r+1}(W)\|x\|_2.
\end{aligned}
\]
\end{proof}

\begin{remark}
The theorem shows that \RASP{} exposes only the residual $R_r$ to pruning.
Thus the pruning error is controlled by the singular-value tail of $W$, not by
the norm of the full matrix. Increasing $r$ monotonically shrinks the residual
tail and therefore tightens the worst-case approximation bound.
\end{remark}

\begin{corollary}[Expected residual-only error]
\label{cor:expected_residual_error}
Let $x$ be a random vector with second-moment matrix
\[
    \Sigma_x=\mathbb{E}[xx^\top].
\]
Then
\[
\begin{aligned}
    \mathbb{E}\|Wx-\widetilde W_{r,M}x\|_2^2
    &=\\
    \mathrm{tr}\!\left(
    (I-M)R_r^\top R_r(I-M)\right.
    &\qquad\left. \Sigma_x
    \right).
\end{aligned}
\]
Moreover,
\[
    \mathbb{E}\|Wx-\widetilde W_{r,M}x\|_2^2
    \le
    \sigma_{r+1}(W)^2\,\mathrm{tr}(\Sigma_x).
\]
\end{corollary}

\begin{proof}
Let
\[
    E=R_r(I-M).
\]
Then
\[
    Wx-\widetilde W_{r,M}x=Ex.
\]
Therefore,
\[
    \mathbb{E}\|Ex\|_2^2
    =
    \mathbb{E}[x^\top E^\top E x]
    =
    \mathrm{tr}(E^\top E\Sigma_x).
\]
Substituting $E=R_r(I-M)$ gives
\[
    E^\top E
    =
    (I-M)R_r^\top R_r(I-M),
\]
and hence
\[
\begin{aligned}
    \mathbb{E}\|Wx-\widetilde W_{r,M}x\|_2^2
    &= \\
    \mathrm{tr}\!\left(
    (I-M)R_r^\top R_r(I-M)\right.
    &\qquad\left.\Sigma_x
    \right).
\end{aligned}
\]
For the upper bound,
\[
    \mathrm{tr}(E^\top E\Sigma_x)
    \le
    \|E^\top E\|_2\mathrm{tr}(\Sigma_x)
    =
    \|E\|_2^2\mathrm{tr}(\Sigma_x).
\]
Using
\[
    \|E\|_2
    =
    \|R_r(I-M)\|_2
    \le
    \sigma_{r+1}(W)
\]
finishes the proof.
\end{proof}

\subsection{Equal-budget low-rank versus top-$k$ column pruning}
\label{subsec:equal_budget}

We next compare low-rank approximation and top-$k$ column pruning under equal
nominal parameter count. This comparison is not meant to claim that low-rank
always beats pruning. Rather, it identifies an exact and measurable condition
under which the low-rank approximation is strictly better.

\begin{lemma}[Budget equality]
\label{lem:budget_equality}
Let $A_r\in\mathbb{R}^{m\times r}$ and
$B_r\in\mathbb{R}^{r\times n}$. Then
\[
    \mathrm{params}(A_r)+\mathrm{params}(B_r)=r(m+n).
\]
If $P(W,k)$ is a pruning function that keeps exactly $k$ columns of $W\in\mathbb{R}^{m\times n}$, then,
ignoring support-index metadata,
\[
    \mathrm{params}(P(W,k))=mk.
\]
Therefore,
\[
    \mathrm{params}(P(W,k))
    =
    \mathrm{params}(A_r)+\mathrm{params}(B_r)
\]
if and only if
\[
    mk=r(m+n).
\]
Equivalently,
\[
    k=\frac{r(m+n)}{m}
\]
must be an integer in $\{0,\dots,n\}$.
\end{lemma}

\begin{proof}
The factor $A_r$ contains $mr$ entries and $B_r$ contains $rn$ entries.
Therefore the low-rank representation stores
\[
    mr+rn=r(m+n)
\]
floating-point values. A pruned matrix keeping $k$ full columns stores
\[
    mk
\]
floating-point values. Equating these counts gives
\[
    mk=r(m+n),
\]
and solving for $k$ gives
\[
    k=\frac{r(m+n)}{m}.
\]
The value of $k$ must be an integer between $0$ and $n$ for exact budget
matching to be feasible.
\end{proof}

\begin{theorem}[When low-rank beats equal-budget top-$k$ column pruning]
\label{thm:low_rank_beats_pruning}
Let $W\in\mathbb{R}^{m\times n}$ and let $L_r=A_rB_r$ be its rank-$r$ SVD approximation. 
Let $P(W,k)$ be any top-$k$ column pruning operator that keeps $k$ columns and zeroes the rest. 
Suppose the parameter budgets match:
\[
    mk=r(m+n).
\]
Let
\[
    c_j=\|w_j\|_2
\]
denote the norm of column $j$ of $W$, and let
\[
    c_{(1)}\ge c_{(2)}\ge \cdots \ge c_{(n)}
\]
denote the sorted column norms. If
\[
    \sum_{i>r}\sigma_i(W)^2
    <
    \sum_{j>k} c_{(j)}^2,
\]
then
\[
    \|W-A_rB_r\|_F
    <
    \|W-P(W,k)\|_F
\]
for every score-based top-$k$ column pruning rule $P$.
\end{theorem}

\begin{proof}
Since $L_r=A_rB_r$ is the rank-$r$ SVD approximation of $W$, the
Eckart--Young--Mirsky theorem gives
\[
    \|W-A_rB_r\|_F^2
    =
    \|W-L_r\|_F^2
    =
    \sum_{i>r}\sigma_i(W)^2.
\]

Now consider any kept-column set $S\subseteq[n]$ with $|S|=k$. Let $M_S$ be
the corresponding diagonal mask, so that
\[
    P_S(W)=WM_S.
\]
Then
\[
    W-P_S(W)
    =
    W-WM_S
    =
    W(I-M_S).
\]
The matrix $W(I-M_S)$ contains exactly the dropped columns of $W$ and zeros in
the kept-column positions. Therefore, by additivity of the Frobenius norm over
columns,
\[
    \|W-P_S(W)\|_F^2
    =
    \sum_{j\notin S}\|w_j\|_2^2.
\]

Among all subsets $S$ of size $k$, this dropped-column energy is minimized by
keeping the $k$ columns with largest column norms. Hence the best possible
$k$-column pruning error is
\[
    \min_{|S|=k}\|W-P_S(W)\|_F^2
    =
    \sum_{j>k}c_{(j)}^2.
\]
Therefore, for any score-based top-$k$ pruning rule $P$,
\[
    \|W-P(W,k)\|_F^2
    \ge
    \sum_{j>k}c_{(j)}^2.
\]
By assumption,
\[
    \sum_{i>r}\sigma_i(W)^2
    <
    \sum_{j>k}c_{(j)}^2.
\]
Combining the inequalities gives
\[
    \|W-A_rB_r\|_F^2
    <
    \|W-P(W,k)\|_F^2.
\]
Taking square roots proves
\[
    \|W-A_rB_r\|_F
    <
    \|W-P(W,k)\|_F.
\]
\end{proof}

\begin{remark}
The theorem is exact and sharp. It does not say that low-rank approximation
always beats pruning. It says that low-rank beats every top-$k$ column pruning
rule whenever the singular-value tail beyond rank $r$ is smaller than the
unavoidable energy of the dropped columns at budget-matched $k$. This condition
is directly measurable for each LLM weight matrix.
\end{remark}

\subsection{Operator-norm comparison}
\label{subsec:operator_norm_comparison}

The Frobenius result compares total matrix energy. A complementary spectral-norm
result compares worst-case input perturbation.

\begin{theorem}[Operator-norm comparison]
\label{thm:operator_norm_comparison}
Let $W\in\mathbb{R}^{m\times n}$ and let $L_r$ be its rank-$r$ truncated-SVD
approximation. Let $0\le k<n$, and let $P(W,k)$ be any top-$k$ column
pruning operator. Let $c_{(k+1)}$ denote the $(k+1)$-st largest column
norm of $W$. If
\[
    \sigma_{r+1}(W) < c_{(k+1)},
\]
then
\[
    \|W-L_r\|_2
    <
    \|W-P(W,k)\|_2.
\]
\end{theorem}

\begin{proof}
By the Eckart--Young--Mirsky theorem,
\[
    \|W-L_r\|_2=\sigma_{r+1}(W).
\]

Now consider any kept-column set $S$ with $|S|=k$. The pruned error is
\[
    W-P_S(W)=W(I-M_S).
\]
For any dropped column $j\notin S$,
\[
    (W-P_S(W))e_j=w_j,
\]
where $e_j$ is the $j$-th standard basis vector. Since $\|e_j\|_2=1$,
\[
    \|W-P_S(W)\|_2
    \ge
    \|(W-P_S(W))e_j\|_2
    =
    \|w_j\|_2.
\]
Thus,
\[
    \|W-P_S(W)\|_2
    \ge
    \max_{j\notin S}\|w_j\|_2.
\]
Any set $S$ of size $k$ must drop at least one column whose norm is at least
$c_{(k+1)}$. Therefore,
\[
    \|W-P_S(W)\|_2\ge c_{(k+1)}.
\]
The same lower bound applies to every score-based top-$k$ pruning rule.
Therefore, if
\[
    \sigma_{r+1}(W)<c_{(k+1)},
\]
then
\[
\begin{aligned}
    \|W-L_r\|_2
    &=
    \sigma_{r+1}(W)
    <
    c_{(k+1)} \\
    &\le
    \|W-P(W,k)\|_2.
\end{aligned}
\]
\end{proof}

\begin{corollary}[Worst-case input perturbation]
\label{cor:worst_case_input}
Under the assumptions of Theorem~\ref{thm:operator_norm_comparison}, the
rank-$r$ truncated-SVD approximation has smaller worst-case unit-input error
than any top-$k$ column-pruned approximation:

\[
\begin{aligned}
    &\sup_{\|x\|_2=1}\|(W-L_r)x\|_2 \\
    &\quad < \sup_{\|x\|_2=1}\|(W-P(W,k))x\|_2.
\end{aligned}
\]
\end{corollary}

\begin{proof}
For any matrix $E$,
\[
    \|E\|_2=\sup_{\|x\|_2=1}\|Ex\|_2.
\]
Apply this identity to $E=W-L_r$ and $E=W-P(W,k)$, then use
Theorem~\ref{thm:operator_norm_comparison}.
\end{proof}

\subsection{A column-spread sufficient condition}
\label{subsec:column_spread}

The comparison theorem above is exact but depends on the sorted column-norm
tail. We now give a simpler sufficient condition that is easier to interpret.
It captures a regime in which the matrix is not column-sparse: its energy is
spread across many columns. This is the regime in which coordinate pruning is
structurally disadvantaged relative to low-rank approximation.

\begin{assumption}[Column-energy spread]
\label{ass:column_spread}
There exists $\alpha\in(0,1]$ such that every column of $W$ satisfies
\[
    \|w_j\|_2^2
    \ge
    \alpha \frac{\|W\|_F^2}{n},
    \qquad
    j=1,\dots,n.
\]
\end{assumption}

\begin{theorem}[Spectral decay plus column spread implies low-rank advantage]
\label{thm:column_spread_low_rank_advantage}
Assume $W\in\mathbb{R}^{m\times n}$ satisfies
Assumption~\ref{ass:column_spread}. Let $L_r=A_rB_r$ be the rank-$r$
truncated-SVD approximation of $W$. Let $P(W,k)$ be any top-$k$ column pruning
operator. Suppose the budgets match:
\[
    mk=r(m+n).
\]
If
\[
    \sum_{i>r}\sigma_i(W)^2
    <
    \alpha\left(1-\frac{k}{n}\right)\|W\|_F^2,
\]
then
\[
    \|W-A_rB_r\|_F
    <
    \|W-P(W,k)\|_F
\]
for every score-based top-$k$ column pruning rule $P$.
\end{theorem}

\begin{proof}
By Assumption~\ref{ass:column_spread}, every dropped column contributes at
least
\[
    \alpha\frac{\|W\|_F^2}{n}
\]
to the squared Frobenius error. Since any top-$k$ column pruning rule drops
$n-k$ columns,
\[
\begin{aligned}
    \|W-P(W,k)\|_F^2
    &\ge
    (n-k)\alpha\frac{\|W\|_F^2}{n} \\
    &=
    \alpha\left(1-\frac{k}{n}\right)\|W\|_F^2.
\end{aligned}
\]
The SVD approximation satisfies
\[
    \|W-A_rB_r\|_F^2
    =
    \sum_{i>r}\sigma_i(W)^2.
\]
By assumption,
\[
    \sum_{i>r}\sigma_i(W)^2
    <
    \alpha\left(1-\frac{k}{n}\right)\|W\|_F^2.
\]
Therefore,
\[
    \|W-A_rB_r\|_F^2
    <
    \|W-P(W,k)\|_F^2,
\]
and taking square roots gives the desired result.
\end{proof}

\begin{remark}
This theorem gives an interpretable sufficient condition for LLM weight
matrices: low-rank approximation is favored when the singular spectrum decays
rapidly while column energy remains diffuse. Equivalently, low-rank wins when
the matrix is close to a low-dimensional shared subspace but not close to being
column-sparse.
\end{remark}

\subsection{\RASP{} can beat equal-budget direct pruning}
\label{subsec:beat_direct_pruning}

\begin{theorem}[When \RASP{} beats equal-budget direct pruning]
\label{thm:rasp_beats_equal_budget_pruning}
Let \(W\in\mathbb{R}^{m\times n}\), and let
\(W=L_r+R_r\), where \(L_r=A_rB_r\) is the rank-\(r\) truncated-SVD
approximation of \(W\). Let \(P(R_r,q)=R_rM_S\) be a residual column-pruning
operator that keeps \(q\) columns of \(R_r\). The corresponding \RASP{}
approximation is
\[
    \widetilde W_{r,S}
    =
    A_rB_r + P(R_r,q).
\]
Ignoring support-index metadata, its parameter count is
\[
    r(m+n)+mq.
\]
Let \(P(W,K)\) be a direct column-pruning operator on \(W\) with the same
parameter budget, so that
\[
    mK = r(m+n)+mq.
\]
Equivalently,
\[
    K = q+\frac{r(m+n)}{m}.
\]
Let \(c_{(1)}\ge \cdots \ge c_{(n)}\) denote the sorted column norms of \(W\).
If
\[
    \|R_r-P(R_r,q)\|_F^2
    <
    \sum_{j>K} c_{(j)}^2,
\]
then
\[
    \|W-\widetilde W_{r,S}\|_F^2
    <
    \|W-P(W,K)\|_F^2
\]
for every score-based direct top-\(K\) column-pruning rule \(P(W,K)\).
\end{theorem}

\begin{proof}
By construction,
\[
\begin{aligned}
    W-\widetilde W_{r,S}
    &=
    W-\left(A_rB_r+P(R_r,q)\right) \\
    &=
    (L_r+R_r)-\left(L_r+P(R_r,q)\right) \\
    &=
    R_r-P(R_r,q).
\end{aligned}
\]
Therefore,
\[
    \|W-\widetilde W_{r,S}\|_F^2
    =
    \|R_r-P(R_r,q)\|_F^2.
\]

For any direct top-\(K\) column-pruning rule \(P(W,K)\), the error is the
energy of the dropped columns of \(W\). The minimum possible direct
top-\(K\) pruning error is obtained by keeping the \(K\) columns of \(W\) with
largest column norms. Hence every direct top-\(K\) rule satisfies
\[
    \|W-P(W,K)\|_F^2
    \ge
    \sum_{j>K} c_{(j)}^2.
\]
By assumption,
\[
    \|R_r-P(R_r,q)\|_F^2
    <
    \sum_{j>K} c_{(j)}^2.
\]
Combining the inequalities gives
\[
    \|W-\widetilde W_{r,S}\|_F^2
    <
    \|W-P(W,K)\|_F^2.
\]
\end{proof}

\subsection{Rank--sparsity interpolation}
\label{subsec:rank_sparsity_interpolation}

\RASP{} forms a continuum between direct pruning and low-rank approximation. Let
$M_\rho$ denote a mask corresponding to sparsity ratio $\rho$, where $\rho=0$
keeps all residual channels and $\rho=1$ removes all residual channels.

\begin{lemma}[Rank--sparsity interpolation]
\label{lem:rank_sparsity_interpolation}
Let
\[
    \widetilde W_{r,\rho}=L_r+R_rM_\rho.
\]
Then:
\[
    r=0
    \quad\Longrightarrow\quad
    \widetilde W_{0,\rho}=WM_\rho,
\]
\[
    \rho=0
    \quad\Longrightarrow\quad
    \widetilde W_{r,0}=W,
\]
and
\[
    \rho=1
    \quad\Longrightarrow\quad
    \widetilde W_{r,1}=L_r.
\]
\end{lemma}

\begin{proof}
If $r=0$, then $L_0=0$ and $R_0=W$. Therefore,
\[
    \widetilde W_{0,\rho}
    =
    L_0+R_0M_\rho
    =
    WM_\rho.
\]
Thus, at rank zero, \RASP{} reduces to the underlying pruning method.

If $\rho=0$, then no residual channels are pruned and $M_\rho=I$. Hence
\[
    \widetilde W_{r,0}
    =
    L_r+R_rI
    =
    L_r+R_r
    =
    W.
\]
Thus, at zero sparsity, \RASP{} recovers the dense matrix exactly.

If $\rho=1$, then all residual channels are removed and $M_\rho=0$. Hence
\[
    \widetilde W_{r,1}
    =
    L_r+R_r0
    =
    L_r.
\]
Thus, at full residual sparsity, \RASP{} recovers the rank-$r$ low-rank
approximation.
\end{proof}

\begin{remark}
The interpolation lemma is exact for the abstract linear surrogate. In a
nonlinear gated MLP implementation, the $\rho=1$ endpoint should be interpreted
with care if the low-rank output path is computed from an unmasked hidden state.
Nevertheless, the linear surrogate captures the core structural principle:
rank controls the dense protected subspace, while sparsity controls how much of
the residual correction is retained.
\end{remark}

\subsection{Counterexamples and limits}
\label{subsec:counterexamples}

The previous theorems provide sufficient conditions under which low-rank
approximation beats top-$k$ pruning. They do not imply that low-rank always
wins. We record two counterexamples to clarify the limits of the theory.

\begin{proposition}[Column-sparse matrices can favor pruning]
\label{prop:column_sparse_counterexample}
There exist matrices $W$ and budget-matched pairs $(r,k)$ for which top-$k$
column pruning has zero error while every rank-$r$ approximation has positive
error.
\end{proposition}

\begin{proof}
For a concrete budget-matched construction, take $m=4$, $n=8$, and $r=2$.
Then
\[
    k=\frac{r(m+n)}{m}=\frac{2(4+8)}{4}=6.
\]
Choose $W\in\mathbb{R}^{4\times 8}$ with exactly six nonzero columns and
rank $3$. A top-$k$ pruning rule that keeps precisely those six nonzero
columns satisfies
\[
    P(W,k)=W,
\]
and therefore
\[
    \|W-P(W,k)\|=0.
\]
However, since $\mathrm{rank}(W)=3>2=r$, no rank-$r$ matrix can equal $W$.
In particular, the rank-$r$ truncated-SVD approximation $L_r$ has positive
error:
\[
    \|W-L_r\|>0.
\]
Thus,
\[
    \|W-L_r\|
    >
    \|W-P(W,k)\|.
\]
\end{proof}

\begin{proposition}[Orthogonal columns can favor pruning]
\label{prop:orthogonal_counterexample}
Suppose $n\le m$ and the columns of $W$ are pairwise orthogonal with norms
\[
    c_{(1)}\ge c_{(2)}\ge \cdots \ge c_{(n)}.
\]
Then the singular values of $W$ are exactly
\[
    c_{(1)},c_{(2)},\dots,c_{(n)}
\]
up to ordering. Consequently,
\[
    \|W-L_r\|_F^2
    =
    \sum_{i>r}c_{(i)}^2,
\]
while the best $k$-column pruning error is
\[
    \min_{|S|=k}\|W-P_S(W)\|_F^2
    =
    \sum_{i>k}c_{(i)}^2.
\]
If $k\ge r$, then
\[
    \min_{|S|=k}\|W-P_S(W)\|_F
    \le
    \|W-L_r\|_F.
\]
Thus, in the orthogonal-column regime, column pruning can be at least as good
as rank-$r$ low-rank approximation when $k\ge r$.
\end{proposition}

\begin{proof}
If the columns of $W$ are orthogonal, then
\[
    W^\top W
\]
is diagonal with entries
\[
    \|w_1\|_2^2,\dots,\|w_n\|_2^2.
\]
Therefore, the singular values of $W$ are exactly the column norms, up to
ordering:
\[
    \sigma_i(W)=c_{(i)}.
\]
The rank-$r$ truncated-SVD Frobenius error is therefore
\[
    \|W-L_r\|_F^2
    =
    \sum_{i>r}\sigma_i(W)^2
    =
    \sum_{i>r}c_{(i)}^2.
\]
The best $k$-column pruning rule keeps the $k$ largest-norm columns, so its
squared error is
\[
    \sum_{i>k}c_{(i)}^2.
\]
If $k\ge r$, then the tail beginning after $k$ is no larger than the tail
beginning after $r$:
\[
    \sum_{i>k}c_{(i)}^2
    \le
    \sum_{i>r}c_{(i)}^2.
\]
Taking square roots gives the result.
\end{proof}

\begin{remark}
These counterexamples clarify the scope of our claims. Low-rank approximation
is not universally superior to pruning. It is superior under spectral decay and
non-column-sparse energy distribution. Conversely, pruning is favored when the
matrix is already close to column-sparse or when its columns are nearly
orthogonal and a sufficient number of high-energy columns can be retained.
\end{remark}

\subsection{Implications for \RASP{}}
\label{subsec:theory_implications}

The theoretical picture is therefore as follows. Direct top-$k$ pruning assumes
that the matrix can be well approximated by retaining a subset of coordinate
directions. Low-rank approximation assumes that the matrix is well approximated
by a low-dimensional shared subspace. \RASP{} combines these two views:
\[
    W=L_r+R_r,
    \qquad
    \widetilde W_{r,M}=L_r+R_rM.
\]
The low-rank component protects the principal subspace, while pruning is applied
only to the residual correction. This gives a structural safeguard against
destructive pruning of high-energy singular directions. The residual-only bound
shows that the resulting error is controlled by the singular-value tail, and the
equal-budget comparison identifies when low-rank structure is fundamentally more
parameter-efficient than coordinate pruning.
\begin{table*}[!t]
\centering
\renewcommand{\arraystretch}{0.92}
\begin{tabular}{lrrrrrrr}
\toprule
\multicolumn{8}{c}{\textbf{Llama 3.2 3B Instruct}} \\
\midrule
Metric & Dense & G & G+\RASP{} & W & W+\RASP{} & T & T+\RASP{} \\
\midrule
GSM8K     & 74.15 & 12.36 & \cellcolor{raspblue}31.99 & 11.14 & \cellcolor{raspblue}35.56 & 68.99 & \cellcolor{raspblue}69.37 \\
MATH500   & 29.40 & 5.00  & \cellcolor{raspblue}13.40 & 5.00  & \cellcolor{raspblue}11.00 & 26.80 & \cellcolor{raspblue}27.60 \\
CoQA      & 79.73 & 78.69 & \cellcolor{raspblue}78.94 & 78.83 & \cellcolor{raspblue}78.94 & 78.42 & \cellcolor{raspblue}78.57 \\
HumanEval & 50.00 & 17.68 & \cellcolor{raspblue}32.32 & 21.34 & \cellcolor{raspblue}36.59 & 48.17 & \cellcolor{raspblue}49.39 \\
Qasper    & 12.86 & 11.70 & \cellcolor{raspblue}12.45 & 10.57 & \cellcolor{raspblue}12.08 & 12.75 & \cellcolor{raspblue}13.05 \\
XSum      & 17.56 & 16.76 & \cellcolor{raspblue}17.08 & 16.81 & \cellcolor{raspblue}17.10 & 16.91 & \cellcolor{raspblue}17.25 \\
Avg.      & 43.95 & 23.70 & \cellcolor{raspblue}\textbf{31.03} & 23.95 & \cellcolor{raspblue}\textbf{31.88} & 42.01 & \cellcolor{raspblue}\textbf{42.54} \\
\midrule

\multicolumn{8}{c}{\textbf{Llama 3 8B Instruct}} \\
\midrule
Metric & Dense & G & G+\RASP{} & W & W+\RASP{} & T & T+\RASP{} \\
\midrule
GSM8K     & 74.91 & 11.60 & \cellcolor{raspblue}20.55 & 10.54 & \cellcolor{raspblue}25.55 & 68.16 & \cellcolor{raspblue}70.81 \\
MATH500   & 25.40 & 4.00  & \cellcolor{raspblue}8.60 & 5.20  & \cellcolor{raspblue}7.80  & 14.00 & \cellcolor{raspblue}19.60 \\
CoQA      & 77.61 & 74.36 & \cellcolor{raspblue}75.74 & 76.47 & \cellcolor{raspblue}77.75 & 75.63 & \cellcolor{raspblue}79.11 \\
HumanEval & 59.76 & 20.12 & \cellcolor{raspblue}27.44 & 23.78 & \cellcolor{raspblue}35.98 & 51.83 & \cellcolor{raspblue}51.83 \\
Qasper    & 12.38 & 10.68 & \cellcolor{raspblue}12.09 & 10.89 & \cellcolor{raspblue}12.29 & 12.68 & \cellcolor{raspblue}13.02 \\
XSum      & 19.33 & 16.55 & \cellcolor{raspblue}18.46 & 16.65 & \cellcolor{raspblue}18.50 & 17.07 & \cellcolor{raspblue}17.60 \\
Avg.      & 44.90 & 22.89 & \cellcolor{raspblue}\textbf{27.15} & 23.92 & \cellcolor{raspblue}\textbf{29.65} & 39.90 & \cellcolor{raspblue}\textbf{42.00} \\
\midrule

\multicolumn{8}{c}{\textbf{Llama 3 70B Instruct}} \\
\midrule
Metric & Dense & G & G+\RASP{} & W & W+\RASP{} & T & T+\RASP{} \\
\midrule
GSM8K     & 87.12 & 59.97 & \cellcolor{raspblue}74.75 & 61.56 & \cellcolor{raspblue}74.98    & 86.20 & \cellcolor{raspblue}86.73 \\
MATH500   & 41.40 & 22.60 & \cellcolor{raspblue}31.60 & 20.20 & \cellcolor{raspblue}32.00 & 36.80 & \cellcolor{raspblue}37.20 \\
CoQA      & 80.66 & 80.88 & \cellcolor{raspblue}80.94 & 80.78 & \cellcolor{raspblue}80.87 & 80.91 & \cellcolor{raspblue}81.04 \\
HumanEval & 80.49 & 37.80 & \cellcolor{raspblue}48.78 & 38.41 & \cellcolor{raspblue}50.61 & 75.61 & \cellcolor{raspblue}76.83 \\
Qasper    & 13.85 & 13.00 & \cellcolor{raspblue}13.36 & 13.08 & \cellcolor{raspblue}13.44 & 13.47 & \cellcolor{raspblue}13.54 \\
XSum      & 19.51 & 18.83 & \cellcolor{raspblue}19.30 & 18.83 & \cellcolor{raspblue}19.46 & 19.37 & \cellcolor{raspblue}19.31 \\
Avg.      & 53.84 & 38.85 & \cellcolor{raspblue}\textbf{44.79} & 38.81 & \cellcolor{raspblue}\textbf{45.23}    & 52.06 & \cellcolor{raspblue}\textbf{52.44} \\
\midrule

\multicolumn{8}{c}{\textbf{Gemma 2 2B IT}} \\
\midrule
Metric & Dense & G & G+\RASP{} & W & W+\RASP{} & T & T+\RASP{} \\
\midrule
GSM8K     & 58.83 & 2.73  & \cellcolor{raspblue}10.46 & 3.03  & \cellcolor{raspblue}10.99 & 49.43 & \cellcolor{raspblue}52.46 \\
MATH500   & 18.20 & 2.40  & \cellcolor{raspblue}2.60  & 1.00  & \cellcolor{raspblue}4.20  & 14.00 & \cellcolor{raspblue}14.00 \\
CoQA      & 78.51 & 64.53 & \cellcolor{raspblue}75.02 & 63.54 & \cellcolor{raspblue}74.97 & 78.30 & \cellcolor{raspblue}78.76 \\
HumanEval & 23.78 & 3.05  & \cellcolor{raspblue}6.10  & 3.05  & \cellcolor{raspblue}6.10  & 20.73 & \cellcolor{raspblue}21.34 \\
Qasper    & 11.01 & 8.92  & \cellcolor{raspblue}8.27  & 8.74  & \cellcolor{raspblue}7.97  & 10.52 & \cellcolor{raspblue}10.80 \\
XSum      & 17.80 & 14.00 & \cellcolor{raspblue}17.66 & 13.92 & \cellcolor{raspblue}16.00 & 17.75 & \cellcolor{raspblue}17.66 \\
Avg.      & 34.69 & 15.94 & \cellcolor{raspblue}\textbf{20.02} & 15.55 & \cellcolor{raspblue}\textbf{20.04} & 31.79 & \cellcolor{raspblue}\textbf{32.50} \\
\midrule

\multicolumn{8}{c}{\textbf{Gemma 2 9B IT}} \\
\midrule
Metric & Dense & G & G+\RASP{} & W & W+\RASP{} & T & T+\RASP{} \\
\midrule
GSM8K     & 79.53 & 43.97 & \cellcolor{raspblue}65.81 & 47.01 & \cellcolor{raspblue}66.34 & 79.15 & \cellcolor{raspblue}79.00 \\
MATH500   & 25.20 & 13.40 & \cellcolor{raspblue}20.80 & 15.40 & \cellcolor{raspblue}21.40 & 25.40 & \cellcolor{raspblue}27.20 \\
CoQA      & 79.17 & 80.14 & \cellcolor{raspblue}80.88 & 80.05 & \cellcolor{raspblue}80.86 & 79.29 & \cellcolor{raspblue}79.61 \\
HumanEval & 56.10 & 24.39 & \cellcolor{raspblue}36.59 & 26.83 & \cellcolor{raspblue}35.98 & 53.66 & \cellcolor{raspblue}51.22 \\
Qasper    & 9.83  & 11.48 & \cellcolor{raspblue}9.61  & 11.17 & \cellcolor{raspblue}9.47  & 9.82  & \cellcolor{raspblue}10.31 \\
XSum      & 19.33 & 16.24 & \cellcolor{raspblue}18.46 & 16.36 & \cellcolor{raspblue}18.50 & 19.11 & \cellcolor{raspblue}19.49 \\
Avg.      & 44.86 & 31.60 & \cellcolor{raspblue}\textbf{38.69} & 32.80 & \cellcolor{raspblue}\textbf{38.76} & 44.41 & \cellcolor{raspblue}\textbf{44.47} \\
\bottomrule
\end{tabular}
\caption{
Generation and reasoning results on GSM8K, MATH500, CoQA, HumanEval, Qasper,
and XSum. \text{G}, \text{W}, \text{T} denote \griffin{}, \wanda{}, and \teal{},
respectively. Dense columns are not sparse; all other columns use sparsity
\(=0.5\). All \RASP{} variants use rank \(r=256\). Higher is better for all
metrics. A dash indicates an unavailable result.
}
\label{tab:gen_results_single_column}
\end{table*}

\begin{table*}[!t]
\centering

\renewcommand{\arraystretch}{0.92}
\begin{tabular}{lrrrrrrr}
\toprule
\multicolumn{8}{c}{\textbf{Llama 3.2 3B Instruct}} \\
\midrule
Metric & Dense & G & G+\RASP{} & W & W+\RASP{} & T & T+\RASP{} \\
\midrule
HS    & 53.27 & 50.91 & \cellcolor{raspblue}51.28 & 50.30 & \cellcolor{raspblue}51.28 & 50.50 & \cellcolor{raspblue}50.35 \\
PiQA  & 76.01 & 74.05 & \cellcolor{raspblue}74.76 & 75.30 & \cellcolor{raspblue}75.14 & 75.03 & \cellcolor{raspblue}75.14 \\
BoolQ & 78.93 & 75.05 & \cellcolor{raspblue}76.21 & 75.11 & \cellcolor{raspblue}76.12 & 76.94 & \cellcolor{raspblue}78.26 \\
ARC-e & 75.34 & 71.76 & \cellcolor{raspblue}71.72 & 72.94 & \cellcolor{raspblue}73.11 & 73.19 & \cellcolor{raspblue}73.44 \\
ARC-c & 43.34 & 39.08 & \cellcolor{raspblue}41.30 & 39.51 & \cellcolor{raspblue}40.96 & 40.53 & \cellcolor{raspblue}42.15 \\
WinoG & 68.82 & 64.96 & \cellcolor{raspblue}66.38 & 64.09 & \cellcolor{raspblue}67.64 & 66.22 & \cellcolor{raspblue}65.75 \\
MMLU  & 60.76 & 45.07 & \cellcolor{raspblue}52.30 & 46.21 & \cellcolor{raspblue}53.17 & 55.31 & \cellcolor{raspblue}56.94 \\
Avg.  & 65.21 & 60.13 & \cellcolor{raspblue}\textbf{61.99} & 60.49 & \cellcolor{raspblue}\textbf{62.49} & 62.53 & \cellcolor{raspblue}\textbf{63.15} \\
\midrule

\multicolumn{8}{c}{\textbf{Llama 3 8B Instruct}} \\
\midrule
Metric & Dense & G & G+\RASP{} & W & W+\RASP{} & T & T+\RASP{} \\
\midrule
HS    & 58.01 & 55.84 & \cellcolor{raspblue}55.84 & 55.31 & \cellcolor{raspblue}55.91 & 55.11 & \cellcolor{raspblue}55.19 \\
PiQA  & 77.69 & 74.32 & \cellcolor{raspblue}76.01 & 74.27 & \cellcolor{raspblue}76.55 & 77.42 & \cellcolor{raspblue}77.58 \\
BoolQ & 84.40 & 80.40 & \cellcolor{raspblue}80.64 & 81.44 & \cellcolor{raspblue}80.52 & 83.52 & \cellcolor{raspblue}83.03 \\
ARC-e & 82.11 & 76.47 & \cellcolor{raspblue}77.82 & 76.22 & \cellcolor{raspblue}77.57 & 79.25 & \cellcolor{raspblue}79.17 \\
ARC-c & 53.58 & 46.50 & \cellcolor{raspblue}45.73 & 46.42 & \cellcolor{raspblue}46.50 & 49.32 & \cellcolor{raspblue}49.23 \\
WinoG & 71.67 & 67.80 & \cellcolor{raspblue}71.27 & 69.53 & \cellcolor{raspblue}70.32 & 70.72 & \cellcolor{raspblue}69.30 \\
MMLU  & 66.77 & 51.20 & \cellcolor{raspblue}57.58 & 52.15 & \cellcolor{raspblue}58.65 & 61.41 & \cellcolor{raspblue}62.85 \\
Avg.  & 70.60 & 64.65 & \cellcolor{raspblue}\textbf{66.41} & 65.05 & \cellcolor{raspblue}\textbf{66.57} & \textbf{68.11} & \cellcolor{raspblue}68.05 \\
\midrule

\multicolumn{8}{c}{\textbf{Llama 3 70B Instruct}} \\
\midrule
Metric & Dense & G & G+\RASP{} & W & W+\RASP{} & T & T+\RASP{} \\
\midrule
HS    & 64.46 & 64.11 & \cellcolor{raspblue}63.72 & 64.17 & \cellcolor{raspblue}64.03 & 63.04 & \cellcolor{raspblue}63.51 \\
PiQA  & 82.10 & 80.90 & \cellcolor{raspblue}80.69 & 80.63 & \cellcolor{raspblue}80.79 & 80.36 & \cellcolor{raspblue}81.07 \\
BoolQ & 87.83 & 85.35 & \cellcolor{raspblue}87.16 & 85.96 & \cellcolor{raspblue}86.61 & 87.71 & \cellcolor{raspblue}88.26 \\
ARC-e & 86.45 & 84.55 & \cellcolor{raspblue}87.72 & 84.81 & \cellcolor{raspblue}85.10 & 85.73 & \cellcolor{raspblue}85.40 \\
ARC-c & 65.19 & 60.75 & \cellcolor{raspblue}61.43 & 62.12 & \cellcolor{raspblue}63.23 & 62.80 & \cellcolor{raspblue}63.23 \\
WinoG & 78.85 & 76.40 & \cellcolor{raspblue}77.35 & 76.09 & \cellcolor{raspblue}76.48 & 76.16 & \cellcolor{raspblue}77.51 \\
MMLU  & 80.22 & 72.38 & \cellcolor{raspblue}76.65 & 72.60 & \cellcolor{raspblue}77.05 & 77.99 & \cellcolor{raspblue}78.69 \\
Avg.  & 77.87 & 74.92 & \cellcolor{raspblue}\textbf{76.39} & 75.20 & \cellcolor{raspblue}\textbf{76.18} & 76.26 & \cellcolor{raspblue}\textbf{76.81} \\
\bottomrule
\end{tabular}
\caption{
Classification results on HellaSwag (HS), PIQA, BoolQ, ARC-Easy (ARC-e),
ARC-Challenge (ARC-c), WinoGrande (WinoG), and MMLU. \(G\), \(W\), and \(T\)
denote \griffin{}, \wanda{}, and \teal{}, respectively. MMLU is evaluated
5-shot; the remaining tasks are evaluated 0-shot. Dense columns are not sparse;
all other columns use sparsity \(=0.5\). All \RASP{} variants use rank
\(r=256\). Higher is better for all metrics.
}
\label{tab:classification_results}
\end{table*}

\section{Experimental Results}
\label{sec:expanded_results}
\subsection{Implementation and Experimental Setup}
\label{sec:expanded_implentation_setup}
Since \griffin{}~\citep{dong2024prompt} and \wanda{}~\citep{sun2023wanda} sparsify MLP layers, we directly apply \RASP{} to the corresponding FFN projections. For \teal{}~\citep{liu2024teal}, \RASP{} is applied only to the MLP layers, where activation sparsification is restricted to the residual correction component, while attention projections remain sparsified following the standard \teal{} implementation. For \teal{}, we use the same calibration scripts, calibration datasets, and prompt tokens provided by the official repository. Across all \RASP{} variants, no additional retraining or finetuning of \RASP{} parameters is performed.

Unless otherwise specified, all generation experiments use greedy decoding. For DeepSeek reasoning tasks, we follow the recommended decoding configuration with temperature 0.6 and top-p=0.9. For classification benchmarks, \griffin{}, \wanda{}, and their corresponding \RASP{} variants apply sparsification across the full input sequence. For \teal{} and \RASP{}+\teal{}, sparsification is applied only to the second half of the sequence to align with the evaluation protocol used in the original \teal{} implementation.

No pruning is applied during the prefill stage for any method on the generation benchmarks, and sparsification is enabled only during autoregressive decoding. For \teal{}, we use the official calibration scripts and datasets from the original repository and adapt \teal{}+\RASP{} to support calibration within the residual decomposition framework.

Reasoning evaluations generate up to 4K tokens for GSM8K and MATH, and up to 32K tokens for AIME24. All experiments are conducted in \texttt{bfloat16} precision on NVIDIA GPUs, using H200 GPUs for 70B-scale models and H100 GPUs for all smaller models. 

\subsection{Structural Diagnostic Experiment}
\label{app:structural_diagnostics}

The structural-diagnostic experiment in Figure~\ref{fig:rasp_structural_diagnostics} is a post hoc layerwise analysis designed to test when \RASP{} provides the largest improvement over its corresponding base sparsification method. Unlike the main benchmark results, which evaluate the full \RASP{}-wrapped model, this analysis isolates individual model--method--layer settings. We evaluate three backbone models, three base methods, and five representative MLP layers per model, giving $45$ measurements in total. For each measurement, we compare the task-aggregate score of the \RASP{}-wrapped variant against the corresponding base method under the same sparsity, rank, and evaluation protocol, and define
\[
\mathrm{Lift}_{m,b,\ell}
=
\mathrm{Score}(\mathrm{RASP}(m,b,\ell))
-
\mathrm{Score}(b;m,\ell),
\]
where $m$ denotes the model, $b$ the base sparsification method, and $\ell$ the target layer.

For each target layer, we compute three structural diagnostics. First, after forming the rank-$r$ truncated-SVD decomposition $W_\ell=L_{\ell,r}+R_{\ell,r}$, we measure spectral decay by the normalized residual tail
\[
\mathrm{TailRatio}(W_\ell)
=
\frac{\|R_{\ell,r}\|_F^2}{\|W_\ell\|_F^2}
=
\frac{\sum_{i>r}\sigma_i(W_\ell)^2}{\sum_i \sigma_i(W_\ell)^2}.
\]
Second, we measure residual-column coherence by normalizing the columns of $R_{\ell,r}$ and averaging the absolute off-diagonal entries of the resulting Gram matrix. This captures whether the residual branch is diffuse across coordinates or dominated by highly aligned residual columns. Third, we measure mask stability by applying the base method's channel-scoring rule to prefill tokens and decoding tokens separately, then computing the normalized overlap between the selected keep sets. When a layer contains multiple MLP projections, the diagnostic is computed per projection and then averaged at the layer level.

We report Pearson and Spearman correlations between each diagnostic and RASP lift across the $45$ model--method--layer measurements. Confidence intervals are obtained by bootstrap resampling the measurements. To check that the trends are not driven only by a particular backbone or sparsification rule, we also compute partial Spearman correlations after removing model and base-method fixed effects. Specifically, we rank-transform both the diagnostic and lift, regress each on model and method indicators, and correlate the resulting residuals. This analysis is intended to explain variation in \RASP{} gains rather than introduce a new evaluation protocol or additional benchmark setting.

\subsection{Expanded Results}
We present the full benchmark results for GSM8K, MATH500, CoQA, HumanEval, Qasper, and XSum in Table \ref{tab:gen_results_single_column} Hellaswag, PiQA, BoolQ, ARC (Easy and Challenge), Winogrande, and MMLU in Table \ref{tab:classification_results}. Discussions on these results are presented in Section \ref{subsec:main_results}. 
Similarly, Table \ref{tab:prefill_pruning} shows the detailed of our ablation on the effects of pruning the prefill sequence for \teal{} and \RASP{} + \teal{}.

\subsection{Generation Scores Across Sparsity Levels}
\label{subsec:gen_sparsity_breakdown}

Table~\ref{tab:gen_sparsity_per_task} expands the Llama 3.2 3B Instruct summary in Table~\ref{tab:gen_sparsity_scaling} into individual generation benchmarks. All 50\% scores reproduce Table~\ref{tab:gen_results_single_column}. At 50\%, the largest gains for both \griffin{} and \wanda{} occur on GSM8K (19.63 and 24.42 points, respectively), followed by HumanEval (14.64 and 15.25 points), while their CoQA scores change by only 0.25 and 0.11 points. This indicates that the average improvement at 50\% is not uniform across tasks.

Across higher sparsity levels, \RASP{} consistently mitigates performance degradation across the six generation benchmarks.
Notably, at 90\% sparsity, wrapping \teal{} with \RASP{} improves GSM8K and CoQA by 17.78 and 20.05 points, respectively.
These improvements highlight the effectiveness of residual-aware sparsification in preserving model capabilities under aggressive sparsification.

\begin{table*}[!t]
\centering
\setlength{\tabcolsep}{3.5pt}
\renewcommand{\arraystretch}{0.97}
\begin{tabular}{@{}lrrrrrrrrrr@{}}
\toprule
 & \multicolumn{5}{c}{\griffin{}} & \multicolumn{5}{c}{\griffin{} + \RASP{}} \\
\cmidrule(lr){2-6}\cmidrule(lr){7-11}
Task & 50\% & 60\%$^*$ & 70\%$^*$ & 80\%$^*$ & 90\%$^*$ & 50\% & 60\%$^*$ & 70\%$^*$ & 80\%$^*$ & 90\%$^*$ \\
\midrule
GSM8K & 12.36 & 9.91 & 7.30 & 5.48 & 4.17 & \cellcolor{raspblue}31.99 & \cellcolor{raspblue}29.38 & \cellcolor{raspblue}25.26 & \cellcolor{raspblue}19.59 & \cellcolor{raspblue}13.92 \\
MATH500 & 5.00 & 4.01 & 2.95 & 2.22 & 1.69 & \cellcolor{raspblue}13.40 & \cellcolor{raspblue}12.31 & \cellcolor{raspblue}10.58 & \cellcolor{raspblue}8.20 & \cellcolor{raspblue}5.83 \\
CoQA & 78.69 & 63.09 & 46.49 & 34.87 & 26.56 & \cellcolor{raspblue}78.94 & \cellcolor{raspblue}72.50 & \cellcolor{raspblue}62.33 & \cellcolor{raspblue}48.34 & \cellcolor{raspblue}34.34 \\
HumanEval & 17.68 & 14.17 & 10.44 & 7.83 & 5.97 & \cellcolor{raspblue}32.32 & \cellcolor{raspblue}29.68 & \cellcolor{raspblue}25.52 & \cellcolor{raspblue}19.79 & \cellcolor{raspblue}14.06 \\
Qasper & 11.70 & 9.38 & 6.91 & 5.18 & 3.95 & \cellcolor{raspblue}12.45 & \cellcolor{raspblue}11.43 & \cellcolor{raspblue}9.83 & \cellcolor{raspblue}7.62 & \cellcolor{raspblue}5.42 \\
XSum & 16.76 & 13.44 & 9.91 & 7.42 & 5.66 & \cellcolor{raspblue}17.08 & \cellcolor{raspblue}15.70 & \cellcolor{raspblue}13.48 & \cellcolor{raspblue}10.46 & \cellcolor{raspblue}7.43 \\
\midrule
\textbf{Avg.} & \textbf{23.70} & \textbf{19.00} & \textbf{14.00} & \textbf{10.50} & \textbf{8.00} & \cellcolor{raspblue}\textbf{31.03} & \cellcolor{raspblue}\textbf{28.50} & \cellcolor{raspblue}\textbf{24.50} & \cellcolor{raspblue}\textbf{19.00} & \cellcolor{raspblue}\textbf{13.50} \\
\midrule
 & \multicolumn{5}{c}{\wanda{}} & \multicolumn{5}{c}{\wanda{} + \RASP{}} \\
\cmidrule(lr){2-6}\cmidrule(lr){7-11}
Task & 50\% & 60\%$^*$ & 70\%$^*$ & 80\%$^*$ & 90\%$^*$ & 50\% & 60\%$^*$ & 70\%$^*$ & 80\%$^*$ & 90\%$^*$ \\
\midrule
GSM8K & 11.14 & 9.07 & 6.88 & 5.12 & 3.95 & \cellcolor{raspblue}35.56 & \cellcolor{raspblue}32.68 & \cellcolor{raspblue}28.22 & \cellcolor{raspblue}22.09 & \cellcolor{raspblue}15.84 \\
MATH500 & 5.00 & 4.07 & 3.09 & 2.30 & 1.77 & \cellcolor{raspblue}11.00 & \cellcolor{raspblue}10.11 & \cellcolor{raspblue}8.73 & \cellcolor{raspblue}6.83 & \cellcolor{raspblue}4.90 \\
CoQA & 78.83 & 64.19 & 48.72 & 36.21 & 27.98 & \cellcolor{raspblue}78.94 & \cellcolor{raspblue}72.56 & \cellcolor{raspblue}62.65 & \cellcolor{raspblue}49.03 & \cellcolor{raspblue}35.16 \\
HumanEval & 21.34 & 17.38 & 13.19 & 9.80 & 7.57 & \cellcolor{raspblue}36.59 & \cellcolor{raspblue}33.63 & \cellcolor{raspblue}29.04 & \cellcolor{raspblue}22.73 & \cellcolor{raspblue}16.30 \\
Qasper & 10.57 & 8.61 & 6.53 & 4.86 & 3.75 & \cellcolor{raspblue}12.08 & \cellcolor{raspblue}11.10 & \cellcolor{raspblue}9.59 & \cellcolor{raspblue}7.50 & \cellcolor{raspblue}5.38 \\
XSum & 16.81 & 13.68 & 10.39 & 7.71 & 5.98 & \cellcolor{raspblue}17.10 & \cellcolor{raspblue}15.72 & \cellcolor{raspblue}13.57 & \cellcolor{raspblue}10.62 & \cellcolor{raspblue}7.62 \\
\midrule
\textbf{Avg.} & \textbf{23.95} & \textbf{19.50} & \textbf{14.80} & \textbf{11.00} & \textbf{8.50} & \cellcolor{raspblue}\textbf{31.88} & \cellcolor{raspblue}\textbf{29.30} & \cellcolor{raspblue}\textbf{25.30} & \cellcolor{raspblue}\textbf{19.80} & \cellcolor{raspblue}\textbf{14.20} \\
\midrule
 & \multicolumn{5}{c}{\teal{}} & \multicolumn{5}{c}{\teal{} + \RASP{}} \\
\cmidrule(lr){2-6}\cmidrule(lr){7-11}
Task & 50\% & 60\%$^*$ & 70\%$^*$ & 80\%$^*$ & 90\%$^*$ & 50\% & 60\%$^*$ & 70\%$^*$ & 80\%$^*$ & 90\%$^*$ \\
\midrule
GSM8K & 68.99 & 62.41 & 51.73 & 36.95 & 22.17 & \cellcolor{raspblue}69.37 & \cellcolor{raspblue}66.86 & \cellcolor{raspblue}61.15 & \cellcolor{raspblue}51.37 & \cellcolor{raspblue}39.95 \\
MATH500 & 26.80 & 24.24 & 20.10 & 14.35 & 8.61 & \cellcolor{raspblue}27.60 & \cellcolor{raspblue}26.60 & \cellcolor{raspblue}24.33 & \cellcolor{raspblue}20.44 & \cellcolor{raspblue}15.90 \\
CoQA & 78.42 & 70.94 & 58.81 & 42.00 & 25.20 & \cellcolor{raspblue}78.57 & \cellcolor{raspblue}75.73 & \cellcolor{raspblue}69.26 & \cellcolor{raspblue}58.18 & \cellcolor{raspblue}45.25 \\
HumanEval & 48.17 & 43.58 & 36.12 & 25.80 & 15.48 & \cellcolor{raspblue}49.39 & \cellcolor{raspblue}47.60 & \cellcolor{raspblue}43.54 & \cellcolor{raspblue}36.57 & \cellcolor{raspblue}28.45 \\
Qasper & 12.75 & 11.53 & 9.56 & 6.83 & 4.10 & \cellcolor{raspblue}13.05 & \cellcolor{raspblue}12.58 & \cellcolor{raspblue}11.50 & \cellcolor{raspblue}9.66 & \cellcolor{raspblue}7.52 \\
XSum & 16.91 & 15.30 & 12.68 & 9.07 & 5.44 & \cellcolor{raspblue}17.25 & \cellcolor{raspblue}16.63 & \cellcolor{raspblue}15.22 & \cellcolor{raspblue}12.78 & \cellcolor{raspblue}9.93 \\
\midrule
\textbf{Avg.} & \textbf{42.01} & \textbf{38.00} & \textbf{31.50} & \textbf{22.50} & \textbf{13.50} & \cellcolor{raspblue}\textbf{42.54} & \cellcolor{raspblue}\textbf{41.00} & \cellcolor{raspblue}\textbf{37.50} & \cellcolor{raspblue}\textbf{31.50} & \cellcolor{raspblue}\textbf{24.50} \\
\bottomrule
\end{tabular}
\caption{Per-task scores for Llama 3.2 3B Instruct across sparsity
levels ranging from 50\% to 90\%, grouped by base sparsification
method with and without \RASP{}. The 50\% results reproduce
Table~\ref{tab:gen_results_single_column}. Higher is better.}
\label{tab:gen_sparsity_per_task}
\end{table*}

\begin{table*}[!t]
\centering
\renewcommand{\arraystretch}{0.92}
\begin{tabular}{lrrrrrrr}
\toprule
\multicolumn{8}{c}{\textbf{Llama 3.2 3B Instruct}} \\
\midrule
Metric & Dense & \makecell{T\\0\%} & \makecell{T+R\\0\%}
& \makecell{T\\50\%} & \makecell{T+R\\50\%}
& \makecell{T\\100\%} & \makecell{T+R\\100\%} \\
\midrule
GSM8K     & 74.15 & 68.99 & \cellcolor{raspblue}69.37 & 64.59 & \cellcolor{raspblue}69.14 & 58.07 & \cellcolor{raspblue}63.31 \\
MATH500   & 29.40 & 26.80 & \cellcolor{raspblue}27.60 & 27.60 & \cellcolor{raspblue}29.40 & 21.20 & \cellcolor{raspblue}25.60 \\
CoQA      & 79.73 & 78.42 & \cellcolor{raspblue}78.57 & 77.54 & \cellcolor{raspblue}78.59 & 75.89 & \cellcolor{raspblue}76.88 \\
HumanEval & 50.00 & 48.17 & \cellcolor{raspblue}49.39 & 46.34 & \cellcolor{raspblue}50.61 & 35.37 & \cellcolor{raspblue}43.29 \\
Qasper    & 12.86 & 12.75 & \cellcolor{raspblue}13.05 & 13.84 & \cellcolor{raspblue}13.65 & 13.25 & \cellcolor{raspblue}13.37 \\
Avg.      & 49.23 & 47.03 & \cellcolor{raspblue}\textbf{47.60} & 45.98 & \cellcolor{raspblue}\textbf{48.28} & 40.76 & \cellcolor{raspblue}\textbf{44.49} \\
\(\Delta\)& --    & -2.20 & \cellcolor{raspblue}-1.63 & -3.25 & \cellcolor{raspblue}-0.95 & -8.47 & \cellcolor{raspblue}-4.74 \\
\midrule

\multicolumn{8}{c}{\textbf{Gemma 2 2B IT}} \\
\midrule
Metric & Dense & \makecell{T\\0\%} & \makecell{T+R\\0\%}
& \makecell{T\\50\%} & \makecell{T+R\\50\%}
& \makecell{T\\100\%} & \makecell{T+R\\100\%} \\
\midrule
GSM8K     & 58.83 & 49.43 & \cellcolor{raspblue}52.46 & 47.54 & \cellcolor{raspblue}52.92 & 46.78 & \cellcolor{raspblue}52.62 \\
MATH500   & 18.20 & 14.00 & \cellcolor{raspblue}14.00 & 12.80 & \cellcolor{raspblue}16.60 & 13.80 & \cellcolor{raspblue}15.80 \\
CoQA      & 78.51 & 78.30 & \cellcolor{raspblue}78.76 & 76.64 & \cellcolor{raspblue}78.52 & 74.93 & \cellcolor{raspblue}77.39 \\
HumanEval & 23.78 & 20.73 & \cellcolor{raspblue}21.34 & 22.56 & \cellcolor{raspblue}21.34 & 19.51 & \cellcolor{raspblue}24.39 \\
Qasper    & 11.01 & 10.52 & \cellcolor{raspblue}10.80 & 11.26 & \cellcolor{raspblue}11.39 & 10.98 & \cellcolor{raspblue}11.15 \\
Avg.      & 38.07 & 34.60 & \cellcolor{raspblue}\textbf{35.47} & 34.16 & \cellcolor{raspblue}\textbf{36.15} & 33.20 & \cellcolor{raspblue}\textbf{36.27} \\
\(\Delta\)& --    & -3.47 & \cellcolor{raspblue}-2.59 & -3.91 & \cellcolor{raspblue}-1.91 & -4.87 & \cellcolor{raspblue}-1.80 \\
\midrule

\multicolumn{8}{c}{\textbf{Gemma 2 9B IT}} \\
\midrule
Metric & Dense & \makecell{T\\0\%} & \makecell{T+R\\0\%}
& \makecell{T\\50\%} & \makecell{T+R\\50\%}
& \makecell{T\\100\%} & \makecell{T+R\\100\%} \\
\midrule
GSM8K     & 79.53 & 79.15 & \cellcolor{raspblue}79.00 & 78.70 & \cellcolor{raspblue}80.67 & 78.47 & \cellcolor{raspblue}80.67 \\
MATH500   & 25.20 & 25.40 & \cellcolor{raspblue}27.20 & 27.00 & \cellcolor{raspblue}25.20 & 25.80 & \cellcolor{raspblue}25.20 \\
CoQA      & 79.17 & 79.29 & \cellcolor{raspblue}79.61 & 78.49 & \cellcolor{raspblue}78.68 & 77.95 & \cellcolor{raspblue}78.08 \\
HumanEval & 56.10 & 53.66 & \cellcolor{raspblue}51.22 & 57.93 & \cellcolor{raspblue}56.71 & 53.66 & \cellcolor{raspblue}58.54 \\
Qasper    & 9.83  & 9.82  & \cellcolor{raspblue}10.31 & 10.08 & \cellcolor{raspblue}9.90  & 10.04 & \cellcolor{raspblue}9.82 \\
Avg.      & 49.97 & 49.46 & \cellcolor{raspblue}\textbf{49.47} & \textbf{50.44} & \cellcolor{raspblue}50.23 & 49.18 & \cellcolor{raspblue}\textbf{50.46} \\
\(\Delta\)& --    & -0.50 & \cellcolor{raspblue}-0.50 & 0.47 & \cellcolor{raspblue}0.27 & -0.78 & \cellcolor{raspblue}0.50 \\
\bottomrule
\end{tabular}
\caption{
Effect of prefill sparsification on generation and reasoning tasks. \(T\)
denotes \teal{}, and \(T+R\) denotes \teal{}+\RASP{}. The prefill percentage
indicates the fraction of prefill tokens sparsified: 0\% uses no prefill
sparsification, 50\% sparsifies the final half of the prefill sequence, and
100\% sparsifies the full prefill sequence. \(\Delta\) is the change in Avg.
relative to the dense model. All non-dense columns use sparsity \(=0.5\), and
all \RASP{} variants use rank \(r=256\).
}
\label{tab:prefill_pruning}
\end{table*}

\subsection{Effects of Prefill Sparsification on Generation}
We provide extensive results for prefill sparsification on \teal{} and its corresponding \RASP{} variant in Table \ref{tab:prefill_pruning}. Since \teal{} primarily targets decoding-time sparsification, these experiments evaluate the extent to which both methods remain robust when sparsification is additionally applied during the prefill stage. Across nearly all settings, \teal{}+\RASP{} reduces the performance degradation relative to the dense model and, in several cases, substantially recovers the lost accuracy introduced by prefill pruning. 

The effect is most pronounced for smaller models. On Llama 3.2 3B Instruct, applying \teal{} to the full prefill sequence (100\%) drops performance relative to dense by 8.47 points. In contrast, \teal{}+\RASP{} recovers a significant portion of this degradation, with a lower decrease in performance by 4.74. Similar behaviour is observed on Gemma 2 2B IT, where \RASP{} reduces the gap to the dense model. On the larger Gemma 2 9B IT model, the impact of prefill sparsification is substantially smaller overall, suggesting that the larger model may possess more stable activation under sparsification.

Overall, these results indicate that \RASP{} consistently improves the stability of activation sparsification during prefill processing, especially in smaller models and under aggressive sparsification regimes.

\begin{figure}[h]
    \centering
    \includegraphics[width=0.9\linewidth]{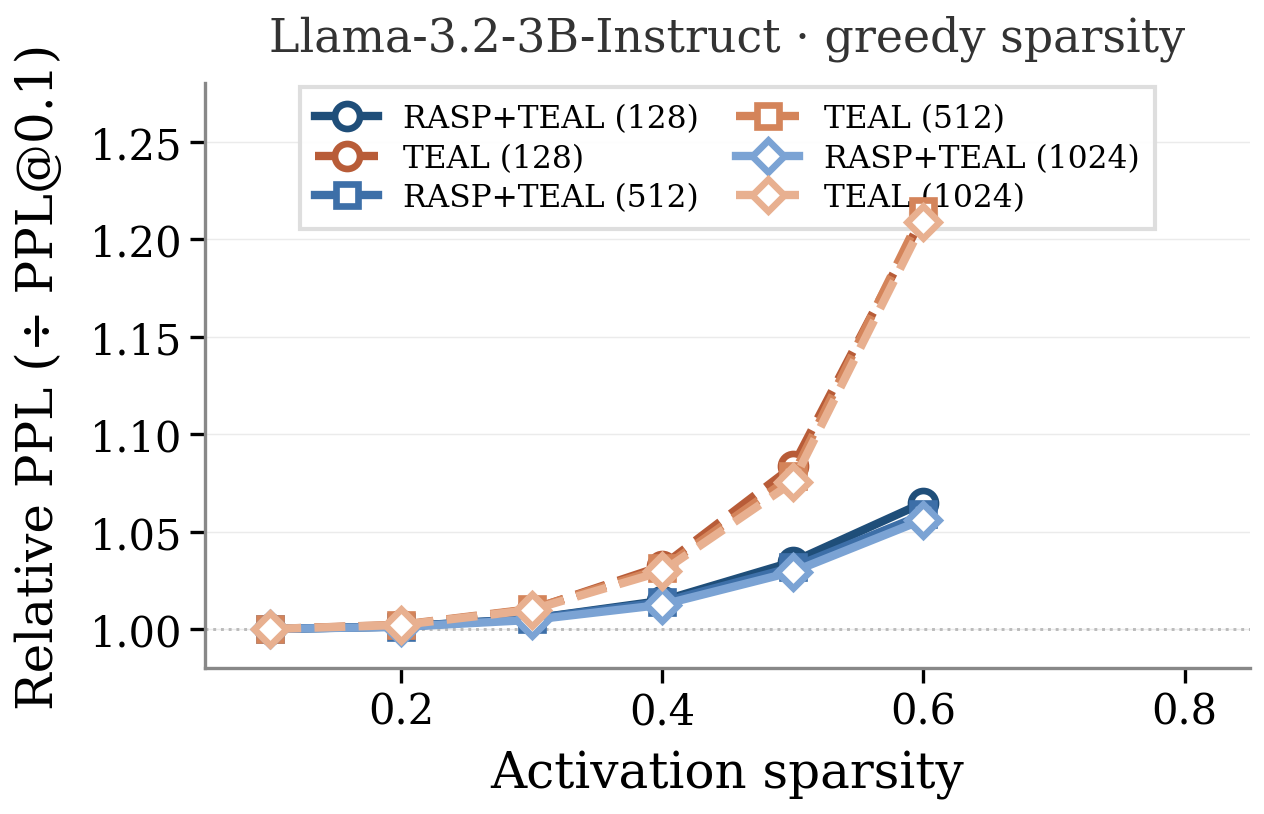}
    \caption{\small WikiText perplexity relative to sparsity 0.1 for Llama-3.2-3B-Instruct under greedy activation sparsity. 
    Solid lines: \RASP{}+\teal{}; dashed: \teal{}. 
    Marker shape denotes evaluation generation length $\in \{128, 512, 1024\}$.}
    \label{fig:sparsity_analysis}
\end{figure}

\paragraph{Is \RASP{} less sensitive to higher sparsity?}

To understand the individual contributions of our proposed components, we conduct an ablation study evaluating the performance of the Llama 3.2 3B Instruct model under varying degrees of greedy activation sparsity. Specifically, we compare our joint approach (\teal{}+\RASP{}) against the baseline \teal{} method across multiple evaluation generation lengths ($128$, $512$, and $1024$ tokens). As shown in the Figure \ref{fig:sparsity_analysis}, the results demonstrate that while both methods perform comparably at lower sparsity levels ($\leq 0.3$), \teal{}+\RASP{} (solid lines) exhibits significantly greater robustness as sparsity increases. At a high activation sparsity of $0.6$, \teal{} alone (dashed lines) suffers from a sharp perplexity explosion while \teal{}+\RASP{} effectively stabilizes the model. Furthermore, this performance gap remains invariant across different evaluation generation lengths, indicating that the structural advantages of \teal{}+\RASP{} are highly consistent and successfully decouple aggressive activation pruning from catastrophic degradation in generation quality.

\subsection{Does rank control error (continued)?}
\label{subsec:rank}

\begin{figure}[t]
    \centering

    \begin{subfigure}{\columnwidth}
        \centering
        \includegraphics[width=\linewidth]{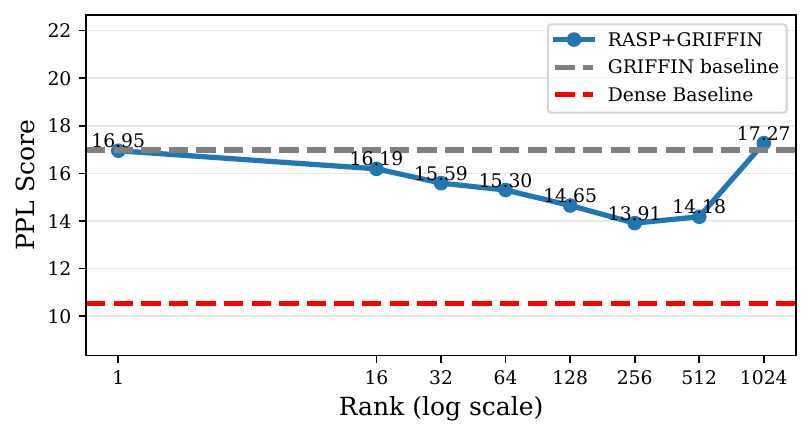}
        \caption{GRIFFIN}
        \label{fig:griffin-ppl-scaling}
    \end{subfigure}

    \vspace{0.75em}

    \begin{subfigure}{\columnwidth}
        \centering
        \includegraphics[width=\linewidth]{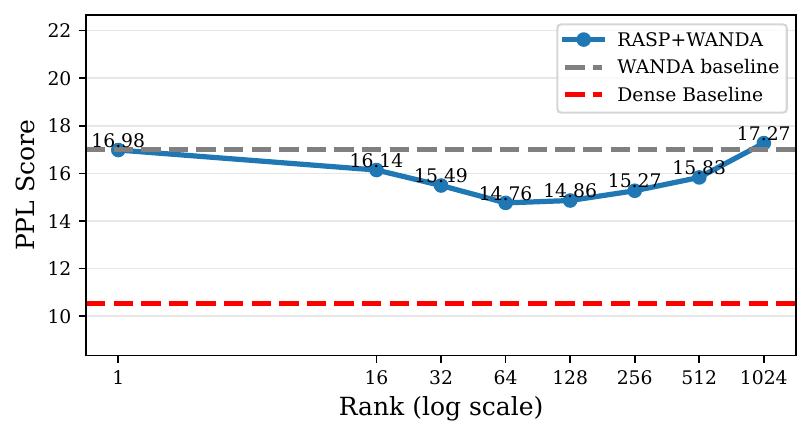}
        \caption{WANDA}
        \label{fig:wanda-ppl-scaling}
    \end{subfigure}

    \vspace{0.75em}

    \begin{subfigure}{\columnwidth}
        \centering
        \includegraphics[width=\linewidth]{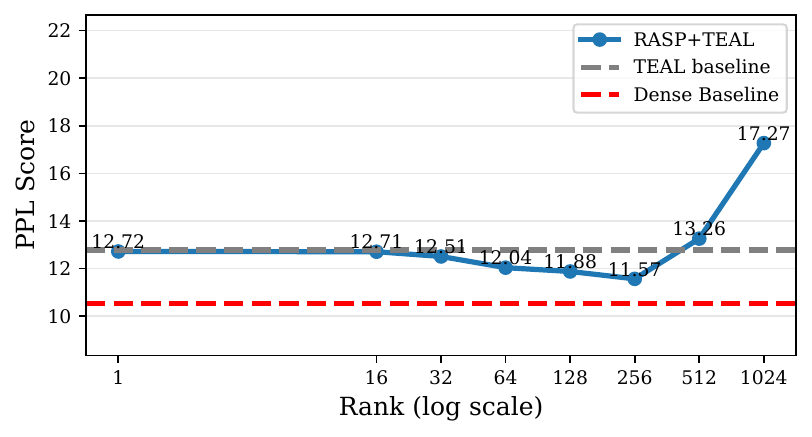}
        \caption{TEAL}
        \label{fig:teal-ppl-scaling}
    \end{subfigure}

    \caption{PPL scaling with rank for RASP combined with GRIFFIN, WANDA, and TEAL at an equivalent sparsity of 50\%. Each plot compares the RASP-enhanced method against the corresponding pruning baseline and dense baseline.}
    \label{fig:ppl-scaling-rank}
\end{figure}

\paragraph{Experimental setup.}
Figure~\ref{fig:ppl-scaling-rank} reports WikiText perplexity (PPL) for RASP applied to a Llama-3-3B model. We use a total sequence length of 1024 tokens, keeping the first 128 tokens dense and applying pruning/sparsification only to the remaining tokens. All methods are evaluated at an equivalent sparsity of 50\%. 
At rank $r=1$, the low-rank matrix $L_r$ contains only one principal component, so RASP is expected to closely match the pruning method it wraps. 
As $r$ increases, $L_r$ captures more structure and the residual becomes less sparse. 
At $r=1024$, the residual has 0\% sparsity, so the observed performance is effectively determined by $L_r$ alone.

\paragraph{Rank scaling behavior.}
Across Figures~\ref{fig:griffin-ppl-scaling}, \ref{fig:wanda-ppl-scaling}, and \ref{fig:teal-ppl-scaling}, RASP follows a consistent rank-scaling pattern. At $r=1$, the PPL is close to the corresponding pruning baseline, confirming that a rank-one $L_r$ has limited capacity and contributes little beyond the wrapped method. As rank increases, PPL improves, indicating that the low-rank component captures useful structure that complements the sparse residual. However, the best performance occurs at intermediate ranks rather than at the maximum rank.

\paragraph{Best operating regime.}
The strongest results in Figure~\ref{fig:ppl-scaling-rank} occur at moderate ranks. In Figure~\ref{fig:griffin-ppl-scaling}, RASP+GRIFFIN improves from 19.95 at $r=1$ to 16.91 at $r=256$. In Figure~\ref{fig:wanda-ppl-scaling}, RASP+WANDA reaches its best PPL of 17.76 earlier, at $r=64$. In Figure~\ref{fig:teal-ppl-scaling}, RASP+TEAL achieves the lowest absolute PPL, improving from 12.72 at $r=1$ to 11.27 at $r=256$. The main distinction is that WANDA peaks at a smaller rank, while GRIFFIN and TEAL continue improving until $r=256$.

\paragraph{High-rank degradation.}
At high ranks, all three subfigures show degradation relative to the best intermediate-rank setting. In particular, at $r=1024$, the residual is no longer sparsified, so the model is effectively relying on $L_r$ alone. The worse PPL at this rank shows that the low-rank component by itself is insufficient and that the sparse residual remains important. Overall, Figure~\ref{fig:ppl-scaling-rank} suggests that RASP is most effective when $L_r$ is large enough to capture useful principal structure, but not so large that the residual contribution is eliminated.

\subsection{LaRoSA}
We implement a \RASP{} variant of LaRoSA~\citep{larosa2025} and evaluate it on classification benchmarks, observing improvements over the baseline LaRoSA configuration (Table~\ref{tab:larosa_classification}). During implementation, we observed that sparsity is enforced in the rotated activation space,
\[
\hat{x}=\mathcal{S}(Qx),
\]
while the reconstructed activation used in subsequent projections becomes
\[
x' = Q^\top \hat{x}.
\]
Although \(\hat{x}\) is sparse by construction, the inverse rotation \(Q^\top\) generally mixes coordinates and can therefore produce a substantially denser activation \(x'\). Consequently,
\[
\mathrm{nnz}(x') \neq \mathrm{nnz}(\hat{x}),
\]
where \(\mathrm{nnz}(\cdot)\) denotes the number of non-zero elements. 
Sparsity in the rotated basis therefore does not necessarily translate to equivalent sparsity in the original activation space. 
We additionally observe that sparsity statistics in the LaRoSA implementation are computed on the rotated activation \(\hat{x}\), rather than on the reconstructed activation \(x'\) participating in downstream matrix multiplications.

We nevertheless include a comparison with a \RASP{} variant to demonstrate the compatibility and versatility of our approach when combined with existing activation sparsification methods.

\begin{table*}[t]
\centering
\resizebox{\textwidth}{!}{%
    \begin{tabular}{llcccccccc}
        \toprule
        Model & Method & HS & PiQA & BoolQ & ARC-e & ARC-c & WinoG & MMLU & Avg. \\
        \midrule

        \multirow{3}{*}{\begin{tabular}[c]{@{}l@{}}Llama 3 3B\\ Instruct\end{tabular}}
        & Dense & 53.27 & 76.01 & 78.93 & 75.34 & 43.34 & 68.82 & 60.76 & 65.21 \\
        \cmidrule(lr){2-10}
        & LaRoSA & 50.95 & 75.19 & 78.01 & 72.56 & 41.98 & 66.22 & 56.00 & 62.99 \\
        & \cellcolor{raspblue}+ \RASP{}
        & \cellcolor{raspblue}51.42
        & \cellcolor{raspblue}75.63
        & \cellcolor{raspblue}77.31
        & \cellcolor{raspblue}72.98
        & \cellcolor{raspblue}41.13
        & \cellcolor{raspblue}66.77
        & \cellcolor{raspblue}56.34
        & \cellcolor{raspblue}\textbf{63.08} \\
        \midrule

        \multirow{3}{*}{\begin{tabular}[c]{@{}l@{}}Llama 3 8B\\ Instruct\end{tabular}}
        & Dense & 58.01 & 77.69 & 84.40 & 82.11 & 53.58 & 71.67 & 66.77 & 70.60 \\
        \cmidrule(lr){2-10}
        & LaRoSA & 55.96 & 76.99 & 82.57 & 79.12 & 48.63 & 69.46 & 61.01 & 67.68 \\
        & \cellcolor{raspblue}+ \RASP{}
        & \cellcolor{raspblue}55.71
        & \cellcolor{raspblue}77.20
        & \cellcolor{raspblue}82.11
        & \cellcolor{raspblue}79.00
        & \cellcolor{raspblue}50.51
        & \cellcolor{raspblue}69.46
        & \cellcolor{raspblue}62.20
        & \cellcolor{raspblue}\textbf{68.03} \\
        \bottomrule
    \end{tabular}%
}
\caption{
Classification results for dense baselines, LaRoSA, and its \RASP{}-wrapped variant at argument sparsity \(=0.5\) (effective sparsity is much higher for LaRoSA). 
All \RASP{} variants use rank \(r=256\).
We include these results to illustrate that \RASP{} can wrap additional sparsification methods beyond the main baselines.
}
\label{tab:larosa_classification}
\end{table*}

\section{Relation to Rank-Aware Inference and Composite Compression}
\label{sec:related_comparison}

This section compares \RASP{} with related sparse-inference and compression methods. We distinguish a shared linear computation from the procedures used to select masks, construct low-rank factors, and compose nonlinear MLP blocks. Table~\ref{tab:related_comparison} summarizes these relationships.

\begin{table*}[t]
\centering
\small
\setlength{\tabcolsep}{4pt}
\renewcommand{\arraystretch}{1.65}
\begin{tabular}{@{}p{0.18\textwidth}p{0.29\textwidth}p{0.48\textwidth}@{}}
\toprule
Method & Linear output \(y\) & Component definition or optimization target \\
\midrule
\griffin{} \citep{dong2024prompt}\newline\teal{} \citep{liu2024teal}
& \(WMx\)
& \(M=\operatorname{diag}(m),\quad m\in\{0,1\}^{n}\) \\
R-Sparse \citep{zhang2025rsparse}
& \(WMx+L_{\mathrm{RS}}(I-M)x\)
& \(L_{\mathrm{RS}}=A_rB_r,\quad\operatorname{rank}(L_{\mathrm{RS}})\le r\) \\
\RASP{} (ours)
& \(L_rx+(W-L_r)Mx\)
& \(L_r=\operatorname{SVD}_r(W),\quad S=(W-L_r)M\) \\
\midrule
LoSparse \citep{pmlr-v202-li23ap}
& \((AB+S)x\)
& \(\operatorname{rank}(AB)\le r,\quad S\in\mathcal S_{\mathrm{ch}}\) \\
OATS \citep{zhang2025oats}
& \((\bar L+\bar S)D^{-1}x\)
& \(\min_{(\bar L,\bar S)\in\mathcal F}\|WD-\bar L-\bar S\|_F^2\) \\
HASSLE-free \citep{makni2025hassle}
& \((L+S)x\)
& \(\min_{(L,S)\in\mathcal F}\mathcal E_X(L+S)\) \\
SSLC \citep{zong2025sslc}
& \((L+S)x\)
& \(\min_{(L,S)\in\mathcal F}\mathcal E_X(L+S)\) \\
3BASiL \citep{makni2025threebasil}
& \((L+S)x\)
& \(\min_{(L,S)\in\mathcal F}\mathcal E_X(L+S)+\lambda\mathcal E_I(L+S)\) \\
CAP \citep{zhou2026cap}
& \((\widetilde L+\widetilde S)x\)
& \(\min_{L+S=W}\|L\|_*+\lambda\|S\|_1\) \\
SALAAD \citep{ma2026salaad}
& \((L+S)x\)
& \(\min_{V=L+S}\ell_{\mathrm{train}}(V)+\alpha\|L\|_*+\beta\|S\|_1\) \\
\midrule
EoRA \citep{liu2026eora}
& \((\widehat W+C)x\)
& \(\min_{\operatorname{rank}(C)\le r}\mathcal E_X(\widehat W+C)\) \\
SPON \citep{xu2026spon}
& \(WM(x)x+W\alpha\)
& \(\alpha\in\R^n,\quad \partial\alpha/\partial x=0\) \\
\bottomrule
\end{tabular}
\caption{Formula-level comparison in a common column-vector convention for a single linear projection. Objectives denote fitting targets, not claims of globally optimal solutions. For CAP, the objective is its initial decomposition; tildes denote the subsequently selected components. For 3BASiL and SSLC, the table shows the decomposition target before further refinement. Symbols and method-specific procedures are explained in the text.}
\label{tab:related_comparison}
\end{table*}

\subsection{A Residual-Aware Wrapper for Channel Masks}
\label{app:wrapper_interface}

Let \(W\in\R^{m\times n}\), let \(L_r\) be its rank-\(r\) truncated-SVD approximation, and set \(R_r=W-L_r\). Let \(\mathcal A\) denote a channel-selection rule and \(M_{\mathcal A}\) its binary diagonal keep-mask. The rule may use activation magnitudes, weight statistics, calibration data, or prompt-level observations. For a given selected mask, the residual-aware wrapper is
\begin{equation}
\label{eq:wrapper_interface}
\begin{aligned}
\mathcal W_{r,\mathcal A}(W;x)
&=L_rx+R_rM_{\mathcal A}x\\
&=\big[L_r+(W-L_r)M_{\mathcal A}\big]x.
\end{aligned}
\end{equation}
The wrapper specifies how the selected mask affects the projection; the underlying rule specifies which channels are retained. At \(r=0\), Equation~\ref{eq:wrapper_interface} reduces to direct masking by \(M_{\mathcal A}\).

For a column mask, the equivalent implementation is
\begin{equation}
\label{eq:wrapper_sparse_correction}
\mathcal W_{r,\mathcal A}(W;x)
=WM_{\mathcal A}x+L_r(I-M_{\mathcal A})x.
\end{equation}
This form evaluates the retained channels with the original weights and supplies a low-rank correction for dropped channels. It avoids storing the dense residual explicitly. A binary row mask \(N\) analogously gives \(L_r+NR_r\), as needed when selecting the output channels of the up and gate projections.

The mask can be reused from the original method or recomputed using residual statistics. These choices define different algorithms: the same-mask identities compare where a fixed mask is applied, whereas recomputing scores or thresholds also changes which channels are selected. In particular, weight-based scores and calibration thresholds need not remain unchanged after replacing \(W\) by \(R_r\).

This interface accommodates the channel masks underlying prompt-conditioned selection and activation thresholding, including \griffin{} and \teal{} \citep{dong2024prompt,liu2024teal}. WINA, WiSparse, and SparseInfer illustrate alternative scoring or selection procedures \citep{wina2025,chen2026wisparse,wang2026sparseinfer}. Their mask-construction procedures can be compared separately from the residual-aware application of a given mask. A weight--activation score, such as that used by \wanda{} \citep{sun2023wanda}, must be instantiated at the relevant channel granularity to fit this interface; an arbitrary elementwise weight mask is a different operator class.

\subsection{Exact Linear Relationship to R-Sparse}
\label{app:rsparse_relationship}

R-Sparse divides the input into retained and dropped channels, applying the full weight matrix to the former and a low-rank approximation to the latter \citep{zhang2025rsparse}. Its Section~3.4 uses a row-vector convention. In our column-vector notation, with keep-mask \(M\) and low-rank factors satisfying \(A_rB_r=L_r\), this computation becomes
\begin{equation}
\label{eq:rsparse_equivalence}
\begin{aligned}
y_{\mathrm{R\text{-}Sparse}}
&=WMx+A_rB_r(I-M)x\\
&=WMx+L_rx-L_rMx\\
&=\big[L_r+(W-L_r)M\big]x.
\end{aligned}
\end{equation}
Thus, for the same mask and low-rank component, the single-layer linear computation is identical to the \RASP{} surrogate. Equation~\ref{eq:wrapper_sparse_correction}, used by our sparse kernel, shares this algebraic form. The wrapper formulation makes this relationship explicit and permits the mask-selection procedure to be varied within a common notation.

The equivalence is conditional on the actual choices of \(M\) and \(L_r\). R-Sparse also searches the allocation between sparse and low-rank computation across layers. Different direction-selection criteria, thresholds, calibration procedures, ranks, or targeted projections can produce different outputs and costs even when the same algebraic form is used. When \(L_r\) is the leading truncated-SVD component, the residual norm is \(\sigma_{r+1}(W)\); a different rank-\(r\) component instead gives a bound involving \(\|W-L_r\|_2\).

This linear identity does not identify two complete gated MLPs. Section~\ref{subsec:rasp_mlp} distinguishes the dense hidden state \(h\) from its masked counterpart \(\widehat h\), using
\[
    y_{\RASP}=L_{2,r}h+R_{2,r}M\widehat h.
\]
Both the hidden-state construction and the input to each output branch must match before whole-block equivalence follows. Their computational costs must likewise be counted when comparing implementations.

\subsection{Relation to Sparse-Plus-Low-Rank Decomposition}
\label{app:composite_relationship}

Composite compression methods approximate a dense projection by
\[
    W\approx L+S,
    \qquad \operatorname{rank}(L)\le r,
\]
where \(S\) satisfies a sparsity constraint. To compare the objectives in Table~\ref{tab:related_comparison}, let \(X\) contain calibration inputs as columns and define
\[
\begin{aligned}
\mathcal E_X(T)&=\tfrac12\|(W-T)X\|_F^2,\\
\mathcal E_I(T)&=\tfrac12\|W-T\|_F^2,\\
\mathcal F&=\{(L,S):\operatorname{rank}(L)\le r,\ S\in\mathcal S\}.
\end{aligned}
\]
Here \(\mathcal S\) denotes each method's prescribed sparse set, rather than a shared sparsity pattern; \(\mathcal S_{\mathrm{ch}}\) specifically denotes channel sparsity. We normalize reconstruction losses to squared Frobenius norms, which preserve the minimizers of the corresponding unsquared norms.

LoSparse learns the low-rank factors and sparse weights through iterative pruning and model adaptation; its final \(AB\) need not equal the initial truncated SVD \citep{pmlr-v202-li23ap}. OATS instead fits an activation-scaled weight matrix, with \(D=\operatorname{diag}(\sqrt{\operatorname{diag}(XX^\top)})\), and maps the fitted components back through \(D^{-1}\). Its alternating low-rank and hard-thresholding updates operate on the scaled matrix \citep{zhang2025oats}. Thus its diagonal activation weighting differs from the full calibration reconstruction target \(\mathcal E_X\).

HASSLE-free and SSLC share the layer-output reconstruction target shown in the table, but use different solvers. HASSLE-free alternates sparse and low-rank subproblems using the calibration reconstruction objective \citep{makni2025hassle}. SSLC uses alternating decomposition with activation-aware scaling and pruning, followed by low-rank recovery \citep{zong2025sslc}. Their identical table entries express a shared target, not identical algorithms. The decomposition stage of 3BASiL additionally includes a weight-reconstruction penalty, giving \(\mathcal E_X+\lambda\mathcal E_I\); it uses three-block ADMM and a subsequent transformer-matching refinement \citep{makni2025threebasil}.

CAP begins with the robust-PCA objective in Table~\ref{tab:related_comparison}, where \(\|\cdot\|_*\) is the nuclear norm and \(\|\cdot\|_1\) is the entrywise \(\ell_1\) norm. It then performs probabilistic global rank and sparsity selection to obtain \(\widetilde L\) and \(\widetilde S\); the initial equality \(W=L+S\) does not assert exact reconstruction after this selection \citep{zhou2026cap}. SALAAD instead treats \(V\) as trainable model weights and couples the training loss to nuclear- and sparse-norm penalties through \(V=L+S\) \citep{ma2026salaad}. Its low-rank and sparse structure is induced during training, whereas CAP decomposes a fixed pretrained weight. The coefficients \(\lambda,\alpha,\beta\) are method-specific regularization parameters.

\RASP{} fixes \(L=L_r\) from the original weight matrix and constructs the sparse correction by masking \(R_r\). In the column-mask setting, this imposes
\[
    L=L_r,\qquad S=R_rM.
\]
The retained entries of the residual are unchanged, and the low-rank principal component remains protected. A jointly optimized decomposition can change the low-rank basis and the values of retained sparse weights. Its resulting pair \((L,S)\) therefore need not admit this fixed-principal-component construction. The common representation \(L+S\) establishes a relationship between the methods, rather than implying that every joint-decomposition algorithm is a special case of Equation~\ref{eq:wrapper_interface}.

The distinction also separates model retraining from decomposition optimization. Several composite methods operate without full-model retraining while still using calibration, iterative fitting, or allocation search. Consequently, the absence of retraining alone does not distinguish \RASP{} from OATS, SSLC, or CAP. The relevant comparisons concern the protected component, the admissible sparse correction, mask granularity, and the operations used to obtain them.

\subsection{Compensation, Geometry, and the Scope of the Comparison}
\label{app:compensation_relationship}

EoRA holds an already compressed weight \(\widehat W\) fixed and fits a rank-constrained correction \(C\) to the compression error \(W-\widehat W\), weighted by the activation eigenspace \citep{liu2026eora}. This yields the reconstruction target \(\mathcal E_X(\widehat W+C)\) in Table~\ref{tab:related_comparison}. In \RASP{}, \(L_r\) is instead extracted from the original weight before residual masking. SPON learns input-independent spontaneous activations \(\alpha\), producing the constant contribution \(W\alpha\) alongside the masked activation path \citep{xu2026spon}. The notation \(M(x)x\) represents its sparsification of an input vector. Its compensation is constant with respect to that input, whereas \(L_rx\) varies with \(x\). The vector \(\alpha\) in the SPON row is unrelated to SALAAD's scalar regularization coefficient.

Low-rank approximation methods, including ASVD, SVD-LLM, and Swift-SVD, study how to construct useful compressed projections \citep{yuan2025asvdactivationawaresingularvalue,wang-etal-2025-svd-llm,qi2026swiftsvd}. PiSSA uses principal components for adapter initialization in fine-tuning \citep{meng2024pissa}. Cut Less, Fold More studies coordinate pruning and low-rank model folding through projection geometry \citep{saukh2026cutless}. These provide decomposition or geometric context, while PRISM uses principal-subspace and residual information in importance scoring and sparsity allocation \citep{wen2026prism}. Spectral information can therefore guide either component construction or channel selection; the two choices should be specified separately.

The guarantees in Sections~\ref{subsec:rasp_properties} and~\ref{subsec:residual_only_bound} concern the stated binary channel-mask operators. A time- or input-dependent mask still satisfies the pointwise residual-only bound for each realized mask. The second-moment trace expression in Corollary~\ref{cor:expected_residual_error} additionally assumes a fixed mask independent of the input. Extending the wrapper notation to arbitrary elementwise pruning, quantization, or learned residual maps requires the corresponding operator assumptions and error analysis.

Finally, activation sparsity, sparse-weight storage, and total model compression quantify different resources. R-Sparse distinguishes module-level and model-level sparsity \citep{zhang2025rsparse}, while \citet{szatkowski2026universal} study tolerance to activation removal across FFN components. Meaningful comparisons specify the targeted projections, realized masks, low-rank overhead, calibration or optimization cost, and measured inference workload. These choices determine how the operator relationships in Equations~\ref{eq:wrapper_interface}--\ref{eq:rsparse_equivalence} translate into inference cost and model behavior.



\end{document}